\pdfoutput=1
\documentclass[10pt,twocolumn,letterpaper]{article}

\usepackage[pagenumbers]{worldrua}

\usepackage{amsmath,amssymb,amsthm}
\usepackage{booktabs}
\usepackage{pifont}
\usepackage{multirow}
\usepackage{caption}
\usepackage{graphicx}
\usepackage{xcolor}
\usepackage{colortbl}
\usepackage{xspace}
\usepackage{algorithm}
\usepackage{algpseudocode}
\usepackage{tikz}
\usetikzlibrary{arrows.meta,positioning,calc,shapes.geometric,fit,backgrounds,decorations.pathreplacing}
\usepackage{pgfplots}
\pgfplotsset{compat=1.17}

\definecolor{linkblue}{RGB}{28,78,140}
\definecolor{imagcolor}{RGB}{38,104,178}%
\definecolor{realcolor}{RGB}{204,102,20}%

\newcommand{\method}{WorldRUA\xspace}
\newcommand{\W}{\mathcal{W}}

\newcommand{\SRours}{90.6\%\xspace}%
\newcommand{\SRrua}{85.0\%\xspace}%
\newcommand{\MemSpeedup}{1.7$\times$\xspace}%

\newcommand{\para}[1]{\noindent\textbf{#1}}
\newcommand{\yesmark}{\ding{51}}
\newcommand{\nomark}{\ding{55}}

\newcommand{\dn}{$\downarrow$}

\definecolor{citeblue}{rgb}{0.21,0.49,0.74}
\usepackage[pagebackref,breaklinks,colorlinks,allcolors=citeblue]{hyperref}

\hypersetup{pdftitle={WorldRUA: Zero-Shot Robot-Use Agents with a Built-in World Model},
  pdfauthor={Guangyang Wu, Zhibin Qin, Wenting Luan, Xiufeng Song, Wenzhen Li, Xinchao Wang, Yongbin Zheng, Xiaohong Liu}}

\usepackage[skins]{tcolorbox}
\definecolor{wuropanel}{RGB}{232,242,251}
\definecolor{wuronavy}{RGB}{28,43,74}
\definecolor{wurotext}{RGB}{38,48,66}
\definecolor{wurolink}{RGB}{36,104,178}
\renewenvironment{abstract}{\small\color{wurotext}\ignorespaces}{\par}

\newcommand{\wuroauthors}{Guangyang Wu\textsuperscript{1,2,*}, Zhibin Qin\textsuperscript{2,*}, Wenting Luan\textsuperscript{3,*}, Xiufeng Song\textsuperscript{1},
  Wenzhen Li\textsuperscript{1},\\ Xinchao Wang\textsuperscript{2}, Yongbin Zheng\textsuperscript{3}, Xiaohong Liu\textsuperscript{1,4,\textdagger}}

\begin{document}
\twocolumn[{%
\renewcommand\twocolumn[1][]{#1}%
\begin{minipage}[t][\dimexpr\textheight-26pt\relax][t]{\textwidth}
\vspace*{-4pt}
\begin{tcolorbox}[enhanced, width=\textwidth, colback=wuropanel, colframe=wuropanel, boxrule=0pt, arc=7pt,
  left=13pt, right=13pt, top=12pt, bottom=10pt]
{\raggedright\sffamily\bfseries\color{wuronavy}\fontsize{19}{23}\selectfont WorldRUA: Zero-Shot Robot-Use Agents with a Built-in World Model\par}
\vspace{10pt}
{\raggedright\sffamily\bfseries\fontsize{10.5}{14.5}\selectfont \wuroauthors\par}
\vspace{7pt}
{\raggedright\small
  \textsuperscript{1}Shanghai Jiao Tong University\hspace{0.9em}\textsuperscript{2}National University of Singapore\\
  \textsuperscript{3}National University of Defense Technology\hspace{0.9em}\textsuperscript{4}Shanghai Innovation Institute\par}
\vspace{8pt}
\begin{abstract}
Robot-use agents let an off-the-shelf language-model agent operate a robot through software, with no robot data and no training.
A coding agent, however, owes much of its competence to its environment: a repository keeps what it has learned, and tests check a change before it ships.
A robot's world offers neither and has no undo, so robot-use agents learn by trial and error on the robot and largely relearn in every task.
We argue that the agent should grow its own world model while it acts, and present \method, which rehearses every program in this model and runs on the robot only the steps that the rehearsal certifies as safe.
Growing the model raises three questions.
How much to model: only enough to decide the next step, a criterion we call \emph{plan sufficiency}, which yields a \emph{foveated} model, coarse everywhere and precise where the next contact depends on it.
When to look: only when a step cannot be certified; the model then names what is in doubt, and the agent \emph{actively} moves a camera to find out.
What to keep: the model itself, which is \emph{persistent} and stays with the scene, so later tasks start from what is already known.
On RoboTwin~2.0, \method succeeds in \SRours of episodes, against \SRrua for the strongest robot-use agent with the same agent model, and takes 37\% less time per episode.
The gain holds with a weaker open-weights agent model, with which \method takes 58\% fewer environment steps than the same baseline on LIBERO-PRO.
Relative to the stronger model, the weaker one doubles the model calls but adds only a tenth more environment steps: its extra trial and error stays in the world model, off the robot.
On a real dual-arm robot, the same system completes 8 of 12 trials across three multi-stage tasks without human intervention, against 5 for the best prior robot-use agent, and scene memory makes later tasks in a familiar scene \MemSpeedup faster.
\end{abstract}

\vspace{6pt}
\noindent{\sffamily\bfseries\small Project Page:}~{\small\textcolor{wurolink}{\url{https://wuro-ai.github.io/WorldRUA/}}}%
\hfill\raisebox{-0.32\height}{\includegraphics[height=0.56cm]{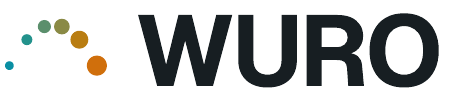}}
\end{tcolorbox}
\vspace{2pt}
\begin{center}
  \centering
  \resizebox{\textwidth}{!}{\providecolor{badred}{RGB}{200,60,50}
\begin{tikzpicture}[x=1in, y=1in, line cap=round, line join=round,
    kwd/.style={font=\fontsize{7.4}{8.2}\selectfont\sffamily\bfseries, inner sep=0pt},
    lab/.style={font=\fontsize{6.8}{7.6}\selectfont\sffamily, text=black!72, align=left, inner sep=1.2pt},
    lead/.style={draw=#1, line width=0.5pt}, lead/.default=imagcolor!85,
    pin/.style={circle, fill=#1, draw=white, line width=0.5pt, inner sep=0pt, minimum size=3.2pt}, pin/.default=imagcolor,
    hdr/.style={anchor=base west, inner sep=0pt, font=\fontsize{9}{10}\selectfont\sffamily\bfseries},
    hdrb/.style={anchor=base west, inner sep=0pt, font=\fontsize{7.6}{8.6}\selectfont\sffamily\bfseries},
  ]
  \def\Wh{3.594}\def\Hh{1.8457}\def\xb{3.70}\def\WF{6.875}\def\seam{1.2838}
  \newcommand{\K}[2]{{\fontsize{7.4}{8.2}\selectfont\sffamily\bfseries\color{#1}#2}}

  \node[hdr, text=black!78] at (0, \Hh+0.095) {Real world};
  \node[hdr, text=imagcolor] at (\seam+0.03, \Hh+0.095) {The agent's own world model};
  \node[hdrb, text=imagcolor] at (\xb, \Hh+0.095) {Each look adds only what the next step needs};
  \draw[black!62, line width=1.1pt, line cap=butt] (0, \Hh+0.04) -- (\seam-0.03, \Hh+0.04);
  \draw[imagcolor, line width=1.1pt, line cap=butt] (\seam+0.03, \Hh+0.04) -- (\Wh, \Hh+0.04);
  \draw[imagcolor!55, line width=0.5pt, line cap=butt] (\xb, \Hh+0.04) -- (\WF, \Hh+0.04);

  \node[anchor=south west, inner sep=0] (img) at (0,0) {\includegraphics[width=\Wh in]{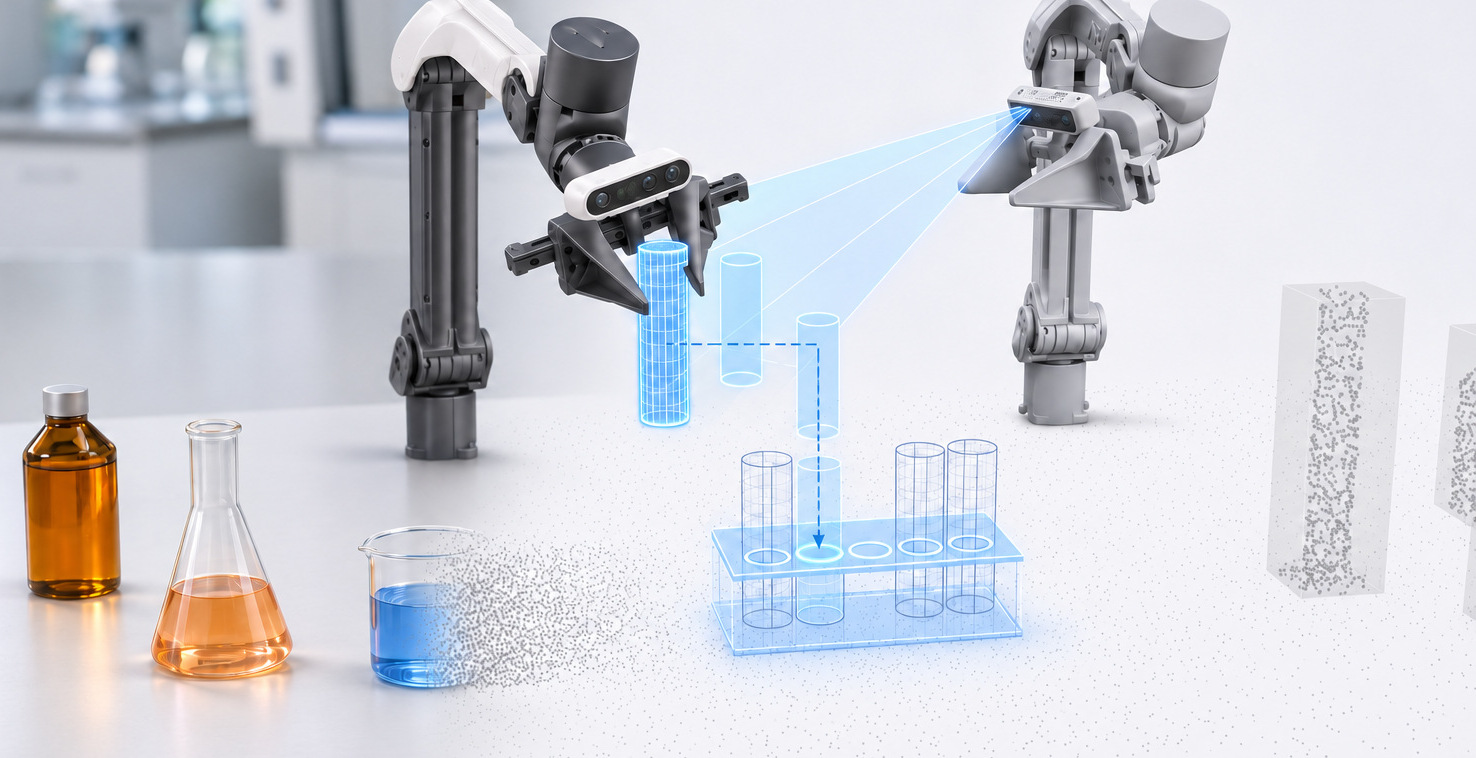}};
  \begin{scope}[shift={(0,0)}, x={(\Wh in,0)}, y={(0,\Hh in)}]
    \node[lab, anchor=south west] (ts) at (0.4755, 0.868) {\K{imagcolor}{Tested}\\[-0.5pt] in the model first};
    \draw[lead] (0.5296, 0.860) -- (0.5525, 0.598) node[pin] {};
    \node[lab, anchor=north, align=center] at (0.5868, 0.124) {\K{imagcolor}{Precise}\\[-0.5pt] where it will touch next};
    \node[lab, anchor=north, align=center] at (0.892, 0.196) {\K{black!62}{Rough}\\[-0.5pt] everywhere else};
    \node[lab, anchor=west, fill=white, fill opacity=0.6, text opacity=1, rounded corners=1.5pt] (inf) at (0.7274, 0.338) {\K{imagcolor}{Inferred}\\[-0.5pt] where hidden};
    \draw[lead] (0.7253, 0.316) -- (0.6857, 0.206) node[pin] {};
  \end{scope}

  \def\cw{1.0183}\def\cg{0.06}\def\ph{0.657}\def\mh{0.6755}\def\ptop{0.21}
  \foreach \i/\cam/\lk/\gain in {
      1/{head camera}/{A first glance}/{everything, {\bfseries\color{black!62}rough}},
      2/{wrist camera}/{A look at the rack}/{+ the rack, {\bfseries\color{imagcolor}precise}},
      3/{wrist camera}/{A look at the tube}/{+ the tube, {\bfseries\color{imagcolor}precise}}}{
    \pgfmathsetmacro{\xl}{\xb + (\i-1)*(\cw+\cg)}
    \pgfmathsetmacro{\xc}{\xl + \cw/2}
    \node[circle, fill=imagcolor, inner sep=0pt, minimum size=8pt, font=\fontsize{5.8}{6.2}\selectfont\sffamily\bfseries, text=white, anchor=west] (n\i) at (\xl, \Hh-\ptop+0.070) {\i};
    \node[anchor=base west, inner sep=0pt, font=\fontsize{6.8}{7.6}\selectfont\sffamily, text=black!72] at (\xl+0.142, \Hh-\ptop+0.045) {\lk};
    \node[anchor=north west, inner sep=0] (p\i) at (\xl, \Hh-\ptop) {\includegraphics[width=\cw in, height=\ph in]{fig/assets/teaser_cam\i c.jpg}};
    \draw[black!35, line width=0.4pt] (p\i.south west) rectangle (p\i.north east);
    \node[anchor=south west, inner sep=1.3pt, rounded corners=1pt, fill=black, fill opacity=0.55, text opacity=1, text=white, font=\fontsize{6.5}{7}\selectfont\sffamily] at ($(p\i.south west)+(0.025,0.025)$) {\cam};
    \draw[imagcolor, line width=0.9pt, -{Stealth[length=3.4pt, width=3.6pt]}] (\xc, \Hh-\ptop-\ph-0.022) -- (\xc, \Hh-\ptop-\ph-0.118);
    \node[anchor=north west, inner sep=0] (m\i) at (\xl, \Hh-\ptop-\ph-0.140) {\includegraphics[width=\cw in, height=\mh in]{fig/assets/teaser_stage\i c.png}};
    \draw[imagcolor, line width=0.7pt] (m\i.south west) rectangle (m\i.north east);
    \node[anchor=north, inner sep=0pt, font=\fontsize{6.8}{7.6}\selectfont\sffamily, text=black!72] at ($(m\i.south)+(0,-0.030)$) {\vphantom{pl}\gain};
  }

  \begin{scope}[shift={(0,-0.99)}, x=1cm, y=1cm]
    \def\sW{17.4625}\def\sA{6.10}\def\sB{12.02}\def\yT{2.28}\def\yB{-0.24}
    \fill[black!5] (0,\yB) rectangle (\sW,\yT);
    \draw[white, line width=1.6pt, line cap=butt] (\sA,\yB) -- (\sA,\yT) (\sB,\yB) -- (\sB,\yT);
    \newcommand{\hd}[2]{\fontsize{8}{9.2}\selectfont\sffamily\bfseries{\color{imagcolor}#1}\ #2}
    \newcommand{\capt}{\fontsize{6.5}{7.4}\selectfont\sffamily}
    \newcommand{\bign}[1]{{\fontsize{17}{17.5}\selectfont\sffamily\bfseries\color{imagcolor}#1}}
    \newcommand{\plate}[5][black!55]{\draw[#1, line width=1.5pt] (#2-0.43,#3) -- (#2-#4/2,#3) (#2+#4/2,#3) -- (#2+0.43,#3);
                                     \draw[#1, line width=1.5pt, opacity=#5] (#2-0.43,#3-0.36) -- (#2-#4/2,#3-0.36) (#2+#4/2,#3-0.36) -- (#2+0.43,#3-0.36);}
    \newcommand{\ttube}[5][]{\begin{scope}[shift={(#2,#3)}, rotate=#4]\path[#1] (-0.105,0.30) -- (0.105,0.30) -- (0.105,-0.14) arc (0:-180:0.105) -- cycle;
                             \path[#5] (-0.135,0.30) rectangle (0.135,0.39);\end{scope}}
    \newcommand{\xmark}[3][badred]{\draw[#1, line width=1.2pt] (#2-0.08,#3-0.08) -- (#2+0.08,#3+0.08) (#2-0.08,#3+0.08) -- (#2+0.08,#3-0.08);}
    \newcommand{\cmark}[3][imagcolor]{\draw[#1, line width=1.2pt] (#2-0.09,#3) -- (#2-0.02,#3-0.08) -- (#2+0.10,#3+0.09);}
    \newcommand{\mcard}[2]{\fill[imagcolor!8] (#1,0.22) rectangle (#2,1.48); \draw[imagcolor!80, line width=0.75pt] (#1,0.22) rectangle (#2,1.48);}
    \newcommand{\rcard}[2]{\fill[black!16] (#1,0.22) rectangle (#2,1.48); \draw[black!50, line width=0.6pt] (#1,0.22) rectangle (#2,1.48);}
    \newcommand{\numblock}[4]{
      \node[anchor=base west, inner sep=0] at (#1,1.03) {\bign{#2}};
      \node[anchor=base west, inner sep=0, text=black!85] at (#1,0.68) {\capt #3};
      \node[anchor=base west, inner sep=0, text=black!58] at (#1,0.30) {\capt #4};}

    \begin{scope}[shift={(0.26,0)}]
      \node[anchor=base west, inner sep=0] at (0,1.80) {\hd{THINK}{before you touch}};
      \mcard{0}{1.0} \mcard{1.08}{2.08} \rcard{2.42}{3.42}
      \plate[imagcolor!75]{0.50}{0.72}{0.34}{0.45} \plate[imagcolor!75]{1.58}{0.72}{0.34}{0.45} \plate[black!60]{2.92}{0.72}{0.34}{1}
      \ttube[fill=imagcolor!22, draw=imagcolor, line width=0.6pt]{0.40}{1.04}{24}{fill=imagcolor!60}
      \xmark{0.30}{0.75}
      \ttube[fill=imagcolor!22, draw=imagcolor, line width=0.6pt]{1.58}{1.06}{0}{fill=imagcolor!60}
      \draw[imagcolor, line width=0.5pt, densely dashed, -{Stealth[length=2.6pt]}] (1.58,0.80) -- (1.58,0.42);
      \cmark{1.90}{1.30}
      \ttube[fill=black!55, draw=black!75, line width=0.6pt]{2.92}{0.68}{0}{fill=black!80}
      \draw[black!55, line width=0.7pt, -{Stealth[length=3pt]}] (2.12,0.85) -- (2.37,0.85);
      \node[anchor=base, inner sep=0, text=black!72] at (0.50,0.00) {\capt collides};
      \node[anchor=base, inner sep=0, text=black!72] at (1.58,0.00) {\capt fits};
      \node[anchor=base, inner sep=0, text=black!72] at (2.92,0.00) {\capt for real};
      \numblock{3.66}{91\%}{task success}{85\% with no model}
    \end{scope}

    \begin{scope}[shift={(\sA+0.26,0)}]
      \node[anchor=base west, inner sep=0] at (0,1.80) {\hd{LOOK}{only when unsure}};
      \mcard{0}{1.30} \mcard{1.86}{3.16}
      \plate[black!55]{0.65}{0.68}{0.40}{0.45} \plate[black!55]{2.51}{0.68}{0.40}{0.45}
      \fill[realcolor, opacity=0.13, rounded corners=2.5pt] (0.65-0.33,0.54) rectangle (0.65+0.33,1.44);
      \draw[realcolor, line width=0.6pt, densely dashed, rounded corners=2.5pt] (0.65-0.33,0.54) rectangle (0.65+0.33,1.44);
      \ttube[fill=white, draw=black!70, line width=0.6pt]{0.65}{1.00}{0}{fill=black!70}
      \fill[imagcolor, opacity=0.25, rounded corners=1.8pt] (2.51-0.16,0.54) rectangle (2.51+0.16,1.44);
      \draw[imagcolor, line width=0.55pt, rounded corners=1.8pt] (2.51-0.16,0.54) rectangle (2.51+0.16,1.44);
      \ttube[fill=white, draw=black!70, line width=0.6pt]{2.51}{1.00}{0}{fill=black!70}
      \draw[imagcolor, line width=0.8pt, -{Stealth[length=3pt]}] (1.38,0.70) -- (1.79,0.70);
      \fill[imagcolor, rounded corners=1pt] (1.42,0.93) rectangle (1.74,1.15); \fill[imagcolor] (1.47,1.14) rectangle (1.56,1.19);
      \fill[white] (1.58,1.04) circle (0.065); \fill[imagcolor] (1.58,1.04) circle (0.03);
      \node[anchor=base, inner sep=0, text=black!72] at (0.65,0.00) {\capt{\bfseries\color{realcolor!90!black}Unsure} if it fits};
      \node[anchor=base, inner sep=0, text=black!72] at (2.51,0.00) {\capt{\bfseries\color{imagcolor}Sure} it fits};
      \numblock{3.36}{2\texttimes}{more precise}{after one look}
    \end{scope}

    \begin{scope}[shift={(\sB+0.26,0)}]
      \node[anchor=base west, inner sep=0] at (0,1.80) {\hd{REMEMBER}{the scene}};
      \begin{scope}[shift={(0.34,0.26)}, x=0.1cm, y=0.108cm]
        \draw[black!50, line width=0.45pt] (1,0) -- (20.4,0) (1,0) -- (1,11.4);
        \draw[black!45, line width=0.9pt, densely dashed] plot coordinates {(1,8.6) (2,8.4) (3,8.7) (4,8.2) (5,8.5) (6,8.3) (7,8.4) (8,8.6) (9,8.2) (10,8.5) (11,8.3) (12,8.4) (13,8.2) (14,8.5) (15,8.3) (16,8.2) (17,8.4) (18,8.1) (19,8.3) (20,8.2)};
        \draw[imagcolor, line width=1.2pt] plot coordinates {(1,8.6) (2,7.8) (3,7.1) (4,6.5) (5,6.1) (6,5.7) (7,5.4) (8,5.2) (9,5.1) (10,5.0) (11,4.9) (12,4.9) (13,4.8) (14,4.8) (15,4.7) (16,4.8) (17,4.7) (18,4.8) (19,4.7) (20,4.8)};
        \fill[imagcolor] (20,4.8) circle (1.4pt); \fill[black!45] (20,8.2) circle (1.2pt);
        \node[anchor=south east, inner sep=1pt, text=black!62] at (20.2,9.3) {\capt model discarded};
        \node[anchor=north east, inner sep=1pt, text=imagcolor] at (20.2,4.4) {\capt model kept};
        \node[anchor=north west, inner sep=1.5pt, text=black!62] at (0.6,0) {\capt task 1};
        \node[anchor=north east, inner sep=1.5pt, text=black!62] at (20.6,0) {\capt task 20};
        \node[rotate=90, anchor=south, inner sep=1pt, text=black!62] at (0.6,5.7) {\capt min per task};
      \end{scope}
      \numblock{2.62}{1.7\texttimes}{faster on later tasks}{20 tasks, same scene}
    \end{scope}
  \end{scope}
\end{tikzpicture}
}
  \captionsetup{hypcap=false}
  
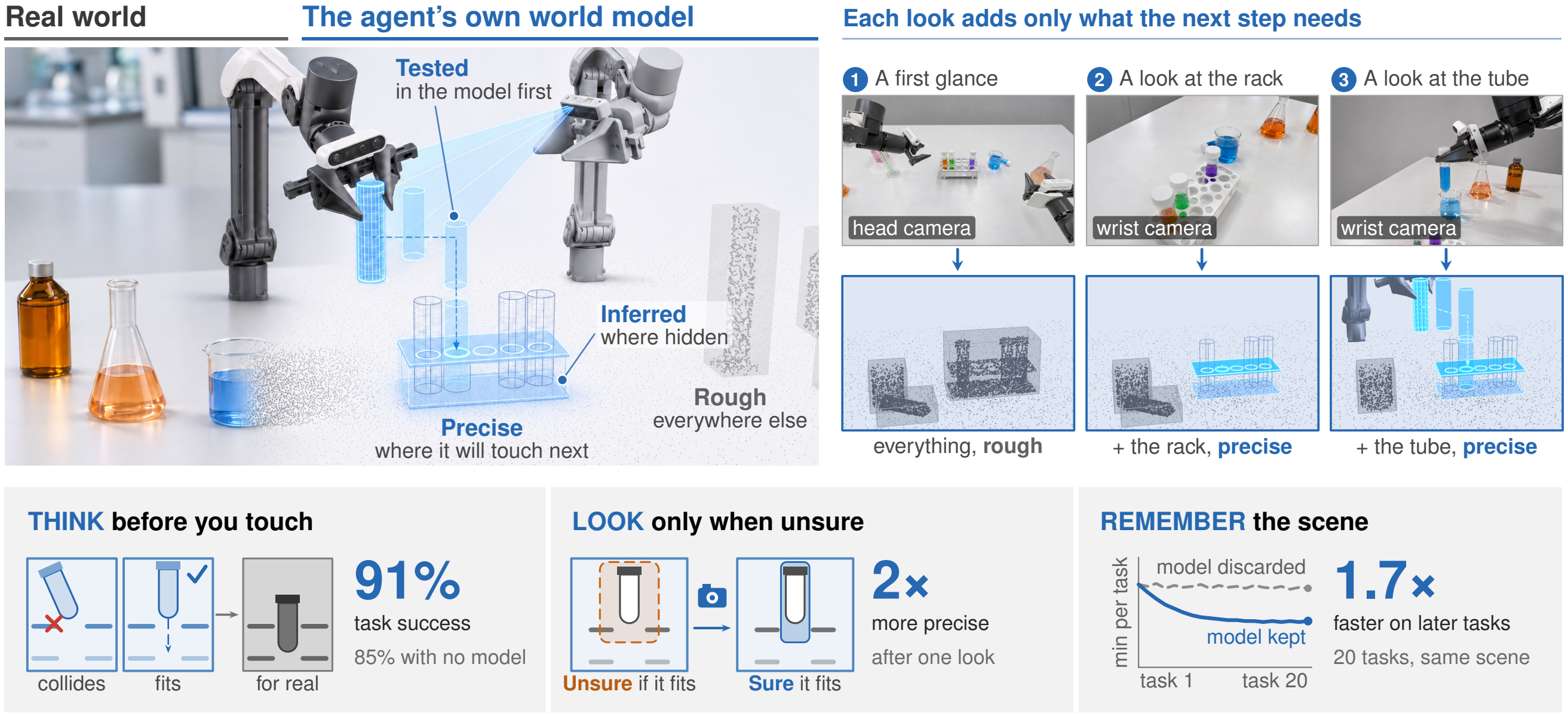
\captionof{figure}{\textbf{A world model of its own.} To insert a test tube, \method rehearses the move in a world model it builds itself: precise where the gripper will touch next, rough elsewhere, and inferred where no camera has seen (\emph{top left}). The model grows one look at a time, each adding only what the next step needs (\emph{top right}; blue: precise, grey points: rough). \emph{Bottom:} what it buys in success, precision, and time.}
  \captionsetup{hypcap=true}
  \label{fig:teaser}
\end{center}%
\vfill
{\footnotesize\noindent\rule{2in}{0.4pt}\par\vspace{2.6pt}
\noindent\hspace*{1.8em}\llap{\textsuperscript{*}}Equal contribution.\par
\noindent\hspace*{1.8em}\llap{\textsuperscript{\textdagger}}Corresponding author.\par}
\end{minipage}%
}]

\section{Introduction}
\label{sec:intro}

Language-guided manipulation requires a robot to turn an open-ended instruction, such as ``put the books back on the shelf'', into a sequence of precise actions in a scene it may never have seen. The prevailing approach learns this mapping end to end. Vision-language-action models (VLAs) map observations and instructions to motor commands~\cite{kim2024openvla,black2024pi0,black2025pi05,neoteai2026n0vtla,li2026jeva}, and world action models (WAMs) additionally predict how the scene will evolve~\cite{ye2026dreamzero,zhou2026tau0wm,fan2026aim,wu2026mwam,neoteai2026n0twam,li2026badwam}. However, both draw their competence from robot data. What they can do is bounded by the embodiments and tasks this data covers, and they remain brittle on long-horizon tasks in unfamiliar scenes~\cite{zhou2025liberopro}. Agentic methods offer an alternative. Robot-use agents (RUAs) let an off-the-shelf language-model agent operate a robot through software, writing control code or calling robot tools itself~\cite{chu2026openrua,ora2026,yuan2026democratizing,gao2026hexashell,chen2026showharness,wang2026thea}. They require no robot data or training, transfer to a new embodiment through its documentation, and improve with the underlying model. They also fit long-horizon tasks, whose difficulty often lies less in motor skill than in judgment, such as what to do next, whether the last step succeeded, and how to recover if it did not~\cite{chen2026arcagi3d}.

Yet RUAs learn in a way that the physical world does not permit. They inherit their loop from computer-use agents (CUAs)~\cite{xie2024osworld}, which act, observe the result, and correct. In digital environments this trial and error is inexpensive, because the environment itself absorbs mistakes: erroneous operations can be reverted, changes can be tested before deployment, and a repository keeps what earlier work has learned~\cite{yang2024sweagent,jimenez2024swebench}. \emph{The physical world, however, has no undo.} A dropped glass cannot be restored, and a collision cannot be taken back. Nor does a robot's world keep what was learned, so an agent largely relearns each scene in every task. Trial and error of this kind is therefore unacceptable for a robot. Instead, the agent should try out its actions in an internal world model before executing them in the real world~\cite{craik1943nature}. Real-to-sim-to-real methods move in this direction. Some reconstruct the workspace as a digital twin and plan in it~\cite{ning2025prompting,xu2025etot,gauthier2026percepttwin,li2026agenticrsr}. Their designs, however, leave three gaps. First, the twin mostly serves to check a plan before execution. What contact reveals during execution, such as a slipped grasp, rarely flows back into it. Second, most reconstruct the whole workspace before acting. This is costly and often unnecessary, since most of the scene never comes close to the gripper. Third, the twin is built before the tasks and is not refined by them, even though an explicit model of the scene could improve with every task.

Human manipulation suggests a different way to model the world. To thread a needle, one does not survey the whole room. The eyes settle on the needle's eye just before the thread arrives, and the rest of the scene is perceived only well enough to avoid collisions~\cite{land1999roles,johansson2001eye}. Human vision is thus \emph{foveated}, sharp where the next contact will happen and coarse elsewhere. Humans also look actively. They lean in, turn an object over, or glance behind it, choosing the view the task requires rather than accepting the one they are given~\cite{bajcsy1988active,ballard1991animate}. In contrast, existing RUAs and twin-based methods mostly perceive passively, from viewpoints they do not choose.

\begin{figure*}[t]
  \centering
  \input{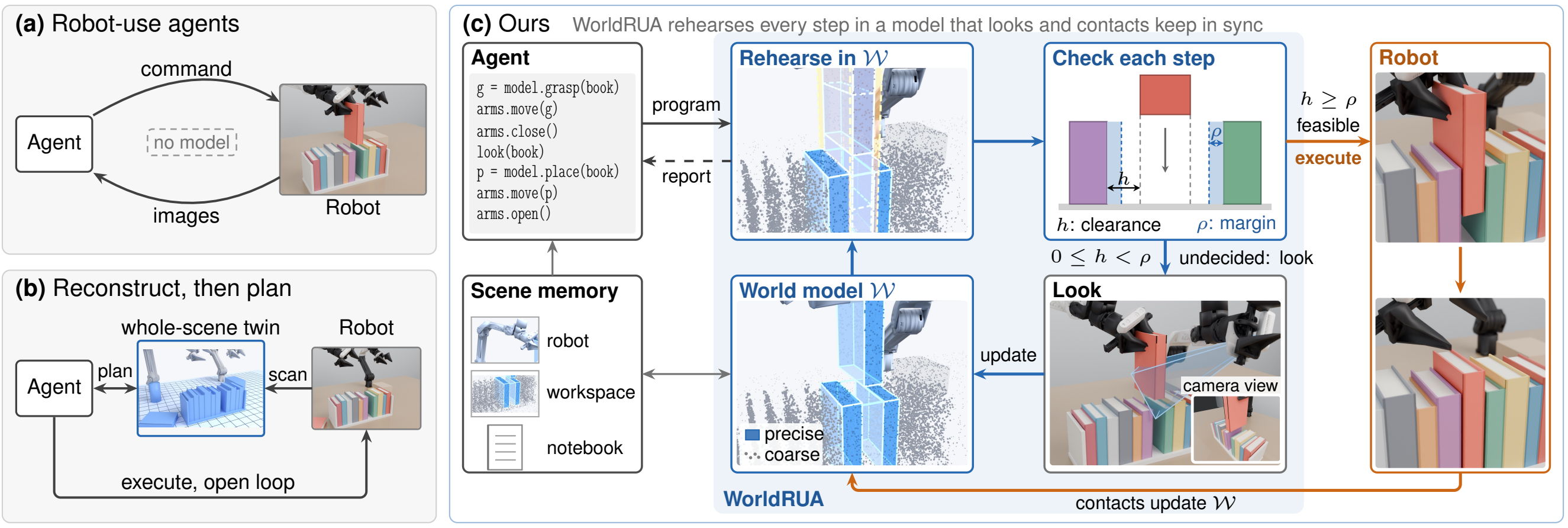}
  \caption{\textbf{Comparison with existing pipelines}, on placing a book in a rack. \textbf{(a)}~A robot-use agent has no model. It acts, observes, and corrects on the robot. \textbf{(b)}~Reconstruct-then-plan methods typically scan the scene into a twin once, plan in it, and execute open loop. \textbf{(c)}~Ours. The agent writes a program, and \method rehearses each step in the world model $\W$, which is precise where a camera has looked closely and coarse elsewhere. A step is feasible if its clearance $h$ exceeds the margin $\rho$ that the uncertainty of $\W$ requires (\cref{eq:rho}), and only feasible steps run on the robot. An undecided step needs a look first, and a report tells the agent which step and why. What the robot sees and touches updates $\W$, which is kept as scene memory. Blue, in the model. Orange, on the robot. The frames are renders.}
  \label{fig:pipeline}
\end{figure*}

Inspired by these observations, we propose \method, a robot-use agent that builds and maintains its own world model while it acts. Our key idea is that the agent should rehearse before it acts. Just as a coding agent tests a program before shipping it, \method rehearses every program in its world model and executes on the robot only the steps that the rehearsal confirms to be safe (\cref{fig:pipeline}). The agent reads the outcome of a rehearsal as it would read a failing test and revises the program, so mistakes are made and corrected in the model rather than on the robot. This world model is not a static copy of the scene. It stays synchronized with the real world and is updated by every look and every contact as the task unfolds. On top of this loop, \method follows three principles.

\emph{Foveated: model only what is necessary.} The model stays coarse overall and becomes precise only where the task demands it. We call the criterion \emph{plan sufficiency}: a model suffices for a step when its remaining uncertainty cannot change whether the step is safe (\cref{sec:sufficiency,fig:teaser}).

\emph{Active: look for what the task needs.} Rather than passively receiving observations, the agent decides what it needs to know and moves its cameras to find out. When the model cannot decide a step, it tells the agent which object is in doubt and how precisely it must be seen, so looks are spent only where a decision depends on them.

\emph{Persistent: the model belongs to the scene, not the task.} What the agent learns about a scene, including the robot within it, is kept and reused by later tasks, so each new task starts from what is already known.

\noindent Our contributions are threefold.
\begin{itemize}
  \item We build \method, a zero-shot robot-use agent with a built-in world model. It replaces trial and error on the robot with rehearsal in a model that stays synchronized with the real world.
  \item We introduce three principles into the system, namely foveated modeling, active perception, and persistent scene memory. Plan sufficiency decides both how much to model and when to look.
  \item On RoboTwin~2.0~\cite{chen2025robotwin2}, \method succeeds in \SRours of episodes, compared with \SRrua for the strongest robot-use agent with the same agent model. On the long-horizon suite of LIBERO-PRO~\cite{zhou2025liberopro}, its success is higher and it takes 58\% fewer environment steps. It also outperforms other RUAs in real robot experiments.
\end{itemize}

\section{Related Work}
\label{sec:related}

\para{Robot-use agents.}
Language models first wrote robot programs over hand-built perception and control interfaces~\cite{liang2023code,singh2023progprompt,huang2023voxposer,huang2024rekep,fu2026capx}, with scene descriptions and success detectors as feedback~\cite{huang2022inner,liu2023reflect}, and ROS-LLM packages such interfaces as a library of ROS actions~\cite{mower2026ros}. Robot-use agents give a general-purpose agent the robot itself: OpenRUA gives a coding agent the robot's native ROS\,2 interface~\cite{chu2026openrua}, and later harnesses vary the model, the embodiment, and the action interface, from writing code to calling curated tools or choosing discrete actions~\cite{ora2026,yuan2026democratizing,gao2026hexashell,chen2026showharness,wang2026thea,talwar2026local}. Agents also coordinate several robots~\cite{qin2025robofactory,kang2025vikir,kang2026mars} and can be attacked through their tools~\cite{li2026sponge}. Robo-Harness~K1 adds calibrated 3D perception tools with tracked anchors~\cite{li2026k1}, SafeHarness obstacle checks around execution~\cite{xu2026safeharness}, Thea a scene graph kept outside the agent's context~\cite{wang2026thea}, and AMP1 an object-level collision model the agent can correct~\cite{chen2026amp}. \method turns such scene state into a model in which every program is rehearsed before the robot moves, and keeps it across tasks.

\para{Modeling before acting.}
Real-to-sim pipelines build simulators of the deployment scene to train policies in~\cite{torne2024rialto,chen2024urdformer,dai2024acdc} or to plan in~\cite{ning2025prompting,xu2025etot,gauthier2026percepttwin}, and agents now perform the reconstruction themselves~\cite{chen2026agenticreal2sim,li2026agenticrsr}; a twin can be kept aligned with tracked poses~\cite{huang2026synctwin}, and its physical parameters identified by probing~\cite{adami2026real2sim,pfaff2025scalablereal2sim} or from video~\cite{jiang2025phystwin}. WorldSketch has a language model sketch the kinematics of the task-relevant objects, plans whole-body motion on the sketch, and revises it when execution disagrees~\cite{wang2026worldsketch}. Task and motion planning checks feasibility in a model before acting, over a domain specified in advance~\cite{kaelbling2011hierarchical,garrett2020pddlstream,garrett2021integrated}; in belief space it also plans observations~\cite{kaelbling2013integrated,garrett2020online,curtis2022long}, and TAMPAgent has a language agent draft such plans over perception and control tools~\cite{mishra2026tampagent}. Learned world models capture how scenes behave in general and predict future observations~\cite{ha2018world,hafner2023dreamerv3,yang2024unisim,bruce2024genie,nvidia2025cosmos,jain2026weaver}. They build on image and video generation~\cite{li2026layert2v,li2026flowdirector,li2026insertfuse,zheng2026a2edit,wu2025animateqr,wu2024text2qr,cui2024face2qr,li2023fastllve,wei2026stepopd} and visual understanding~\cite{tang2025unistd,liu2026scenevlp,guo2025m2f2det,wu2023cheapfake,li2026vid,luo2025trpts}. In most of these the model, or at least its domain, is made before the task, by an engineer, a pipeline, or training, and is at most re-synchronized or rebuilt during it; WorldSketch builds its sketch for the task at hand. In \method the model is grown during the task, by the agent, where its decisions need it, and kept for the tasks that follow.

\para{Seeing and guessing.}
That perception should serve the task goes back to active and animate vision~\cite{bajcsy1988active,aloimonos1988active,ballard1991animate}, next-best-view planning~\cite{connolly1985determination,isler2016information}, and interactive perception~\cite{bohg2017interactive}; recent policies learn where to look~\cite{chuang2024activevision,kerr2025eyerobot} or process images at gaze-dependent resolution~\cite{chuang2025lookfocusact}. Dense motion estimation tracks what moves~\cite{wu2023accflow,wu2026pairformer,li2022hvfi,wu2024pervfi}. Hidden geometry can be inferred by shape completion~\cite{yuan2018pcn,varley2017shape} or primitive fitting~\cite{schnabel2007efficient,paschalidou2019superquadrics}, and human vision completes occluded objects amodally~\cite{kanizsa1979organization}. In \method the agent looks first and guesses second.

\para{Memory and self-models.}
Language agents keep experience as reflections, skills, or principles~\cite{shinn2023reflexion,wang2023voyager,li2026physmem}, and manipulation agents carry notes and code across episodes~\cite{chen2026amp}. Spatial perception systems keep persistent scene representations~\cite{hughes2022hydra,gu2024conceptgraphs} that language planners query~\cite{rana2023sayplan,morin2026asp}, and robots can learn models of their own bodies~\cite{bongard2006resilient,kwiatkowski2019task,chen2022fully,hu2025teaching}. The scene memory of \method joins the last two: one metric model of the workspace and of the robot within it, inherited by later tasks.

\section{Method}
\label{sec:method}

\subsection{System overview}
\label{sec:overview}

\method is a robot-use agent: an off-the-shelf language-model agent that operates a robot through our harness. The robot has one or more arms, each with a parallel gripper and a wrist RGB-D camera, and a head RGB-D camera that overlooks the workspace. A \emph{scene} is a robot at a workspace, and a \emph{session} is a sequence of language tasks in one scene.

The agent acts by writing programs against three interfaces. \texttt{arms} moves the arms and grippers. \texttt{model} answers geometric queries, such as where an object can be grasped. \texttt{look} captures from the cameras the agent chooses. Behind these interfaces, \method keeps a world model $\W$ of the scene and runs one loop (\cref{fig:pipeline}). The agent writes a program, \method rehearses it in $\W$, and the robot executes only the steps that the rehearsal approves. What the robot then sees and touches updates $\W$, and the loop continues.

The rest of this section follows this loop. \Cref{sec:commit} describes rehearsal and execution. \Cref{sec:fwm,sec:active,sec:memory} then describe how $\W$ is built under the three principles. It is foveated, it grows through active looks, and it persists across tasks.

\subsection{Rehearse before acting}
\label{sec:commit}

A robot cannot undo a mistake. \method therefore checks every program in $\W$ before the arm moves.

\para{Rehearsal.}
Programs do not hard-code poses. They ask $\W$ for them when they run, such as a grasp of the book or the pose that brings the book into the slot. The same program therefore serves both rehearsal and execution. During rehearsal, $\W$ moves the robot along each step and measures the clearance $h_j$ between the moving body and every entity $j$ the step does not intend to touch; a program declares its intended contacts (the \texttt{touch} argument in \cref{fig:real}). The clearance must exceed a margin that covers what $\W$ does not know,
\begin{equation}
  \rho_j = k\,\bigl(\sigma_j + \sigma_r + \sigma_{\mathrm{held}}\bigr),
  \label{eq:rho}
\end{equation}
where $\sigma_j$ is the uncertainty of entity $j$ (\cref{sec:fwm}), $\sigma_r$ is the error of the arm, $\sigma_{\mathrm{held}}$ is the uncertainty of any object in the hand, and $k$ is a confidence factor ($k{=}2$ in all experiments). A step is \textsc{feasible} if every clearance exceeds its margin, \textsc{infeasible} if some clearance is negative, and \textsc{undecided} otherwise. The agent reads the resulting trace as it would read a failing test.

\para{Execution.}
Only the steps up to the first one that is not feasible run on the robot. A later step runs only after a look in the program has updated $\W$, and it is then checked again against $\W$ as it now stands. One program can thus carry a whole task, and the agent is called back only when a program stops.

\para{Staying synchronized.}
$\W$ follows the real world through contacts and looks. When a gripper closes or opens on an object, $\W$ applies the expected outcome and widens that object's uncertainty by a bound on what such a contact can do to its pose. When a camera sees the object again, $\W$ re-registers it and narrows the uncertainty to the registration residual. When the robot disagrees with $\W$, for example when a grasp misses or a guarded move meets resistance, the program stops and $\W$ records what the failure revealed. The agent then continues from the real state.

A plan that is checked once and executed open loop cannot react to what contact reveals. In \method, every step is checked against the latest state of the scene.

\subsection{Foveated world model}
\label{sec:fwm}
\label{sec:sufficiency}

Most of a scene never comes near the gripper. \method therefore models the scene coarsely by default and precisely only where a step needs it.

\para{What the model holds.}
$\W$ holds the robot state and a set of entities, one per object. Each entity $e_i$ has observed points, a pose, and an uncertainty $\sigma_i$ that bounds the position error of its surface. $\W$ starts from one head-camera frame and grows with every look. The uncertainty of an entity comes from the depth error of the camera, which grows with range~\cite{khoshelham2012accuracy}, and from the contacts since it was last seen,
\begin{equation}
  \sigma_i = \beta_0+\beta_1 z_i^2 + \sigma^{\mathrm{touch}}_i ,
  \label{eq:sigma}
\end{equation}
where $z_i$ is the closest range from which the entity was seen and $\beta_0,\beta_1$ come from the sensor's data sheet. A head camera a metre away cannot deliver millimetre geometry. A wrist camera at 20\,cm can.

\para{How precise is precise enough.}
The margin of \cref{eq:rho} answers this question. A step that passes the check stays clear even if every entity is off by its full uncertainty, so $\W$ is precise enough for that step. We call this \emph{plan sufficiency}. Entities far from every step pass with a coarse model, and only entities near a contact must be known precisely. The precision of an entity is thus set by how close the program comes to it, not by its category or a global resolution (\cref{fig:teaser}).

\begin{table*}[t]
\centering
\begin{minipage}[t]{0.485\textwidth}
\vspace{0pt}\centering\footnotesize
\renewcommand{\arraystretch}{1.12}
\setlength{\tabcolsep}{5pt}
\captionof{table}{\textbf{LIBERO-PRO (LIBERO-10)} under the position perturbation. Success rate (\%). The trained policies are from the benchmark's leaderboard.}
\label{tab:libero}
\begin{tabular}{@{\hspace{3pt}}llccc@{\hspace{3pt}}}
\toprule
      Method & Agent model & Train. & \shortstack{World\\model} & SR (\%) $\uparrow$ \\
\midrule
    OpenVLA & -- & \yesmark & \nomark & 0.0 \\
    $\pi_0$ & -- & \yesmark & \nomark & 0.0 \\
    $\pi_{0.5}$ & -- & \yesmark & \nomark & 8.0 \\
\midrule
    OpenRUA & Opus~5 & \nomark & \nomark & 60.4 \\
    \addlinespace[2pt]
    \multirow{2}{*}{ORA} & DeepSeek & \nomark & \nomark & 66.4 \\
     & Opus~5.5 & \nomark & \nomark & \underline{80.6} \\
\midrule
    \rowcolor{citeblue!12}
     & DeepSeek & \nomark & \yesmark & 71.4 \\
    \rowcolor{citeblue!12}
    \multirow{-2}{*}{\textbf{\method}} & Opus~5.5 & \nomark & \yesmark & \textbf{82.0} \\
\bottomrule
\end{tabular}
\end{minipage}\hfill
\begin{minipage}[t]{0.485\textwidth}
\vspace{0pt}\centering
\resizebox{\linewidth}{!}{\begin{tikzpicture}[x=1cm,y=0.98cm,font=\scriptsize]
\definecolor{effA}{HTML}{9CA3AF}
\definecolor{effB}{HTML}{D5A15D}
\definecolor{effD}{HTML}{8BBFCB}
\definecolor{effC}{HTML}{247A9A}

\fill[effA] (0.4, 3.85) rectangle (0.60, 4.02);
\node[anchor=west, font=\scriptsize] at (0.65, 3.935) {OpenRUA};
\fill[effB] (4.5, 3.85) rectangle (4.70, 4.02);
\node[anchor=west, font=\scriptsize] at (4.75, 3.935) {ORA};
\fill[effD] (0.4, 3.48) rectangle (0.60, 3.65);
\node[anchor=west, font=\scriptsize] at (0.65, 3.565) {\method (DeepSeek)};
\fill[effC] (4.5, 3.48) rectangle (4.70, 3.65);
\node[anchor=west, font=\scriptsize] at (4.75, 3.565) {\method (Opus 5.5)};

\node[font=\scriptsize\bfseries] at (1.33, 3.05) {Time (min) $\downarrow$};
\draw[gray!20, line width=0.4pt] (0.35, 1.114) -- (2.30, 1.114);
\draw[gray!20, line width=0.4pt] (0.35, 2.228) -- (2.30, 2.228);
\node[anchor=east, font=\tiny, text=gray!80, inner sep=1.5pt] at (0.35, 0) {0};
\node[anchor=east, font=\tiny, text=gray!80, inner sep=1.5pt] at (0.35, 1.114) {15};
\node[anchor=east, font=\tiny, text=gray!80, inner sep=1.5pt] at (0.35, 2.228) {30};
\draw[gray!60, line width=0.6pt] (0.35, 0) -- (2.30, 0);

\fill[effA] (0.46, 0) rectangle (0.84, 2.427);
\node[font=\fontsize{6}{7}\selectfont, anchor=south, inner sep=1pt] at (0.65, 2.427) {32.7};
\fill[effB] (0.92, 0) rectangle (1.30, 1.424);
\node[font=\fontsize{6}{7}\selectfont, anchor=south, inner sep=1pt] at (1.11, 1.424) {19.2};
\fill[effD] (1.38, 0) rectangle (1.76, 0.957);
\node[font=\fontsize{6}{7}\selectfont, anchor=south, inner sep=1pt] at (1.57, 0.957) {12.9};
\fill[effC] (1.84, 0) rectangle (2.22, 0.730);
\node[font=\fontsize{6}{7}\selectfont, anchor=south, inner sep=1pt] at (2.03, 0.730) {9.8};

\node[font=\scriptsize\bfseries] at (4.33, 3.05) {Env. steps $\downarrow$};
\draw[gray!20, line width=0.4pt] (3.35, 1.300) -- (5.30, 1.300);
\draw[gray!20, line width=0.4pt] (3.35, 2.600) -- (5.30, 2.600);
\node[anchor=east, font=\tiny, text=gray!80, inner sep=1.5pt] at (3.35, 0) {0};
\node[anchor=east, font=\tiny, text=gray!80, inner sep=1.5pt] at (3.35, 1.300) {2.5k};
\node[anchor=east, font=\tiny, text=gray!80, inner sep=1.5pt] at (3.35, 2.600) {5k};
\draw[gray!60, line width=0.6pt] (3.35, 0) -- (5.30, 0);

\fill[effA] (3.46, 0) rectangle (3.84, 2.424);
\node[font=\fontsize{6}{7}\selectfont, anchor=south, inner sep=1pt] at (3.65, 2.424) {4,662};
\fill[effB] (3.92, 0) rectangle (4.30, 1.317);
\node[font=\fontsize{6}{7}\selectfont, anchor=south, inner sep=1pt] at (4.11, 1.317) {2,533};
\fill[effD] (4.38, 0) rectangle (4.76, 0.552);
\node[font=\fontsize{6}{7}\selectfont, anchor=south, inner sep=1pt] at (4.57, 0.552) {1,061};
\fill[effC] (4.84, 0) rectangle (5.22, 0.502);
\node[font=\fontsize{6}{7}\selectfont, anchor=south, inner sep=1pt] at (5.03, 0.502) {966};

\node[font=\scriptsize\bfseries] at (7.33, 3.05) {Model calls $\downarrow$};
\draw[gray!20, line width=0.4pt] (6.35, 1.300) -- (8.30, 1.300);
\draw[gray!20, line width=0.4pt] (6.35, 2.600) -- (8.30, 2.600);
\node[anchor=east, font=\tiny, text=gray!80, inner sep=1.5pt] at (6.35, 0) {0};
\node[anchor=east, font=\tiny, text=gray!80, inner sep=1.5pt] at (6.35, 1.300) {60};
\node[anchor=east, font=\tiny, text=gray!80, inner sep=1.5pt] at (6.35, 2.600) {120};
\draw[gray!60, line width=0.6pt] (6.35, 0) -- (8.30, 0);

\fill[effA] (6.46, 0) rectangle (6.84, 2.396);
\node[font=\fontsize{6}{7}\selectfont, anchor=south, inner sep=1pt] at (6.65, 2.396) {110.6};
\fill[effB] (6.92, 0) rectangle (7.30, 1.424);
\node[font=\fontsize{6}{7}\selectfont, anchor=south, inner sep=1pt] at (7.11, 1.424) {65.7};
\fill[effD] (7.38, 0) rectangle (7.76, 1.189);
\node[font=\fontsize{6}{7}\selectfont, anchor=south, inner sep=1pt] at (7.57, 1.189) {54.9};
\fill[effC] (7.84, 0) rectangle (8.22, 0.559);
\node[font=\fontsize{6}{7}\selectfont, anchor=south, inner sep=1pt] at (8.03, 0.559) {25.8};

\end{tikzpicture}}

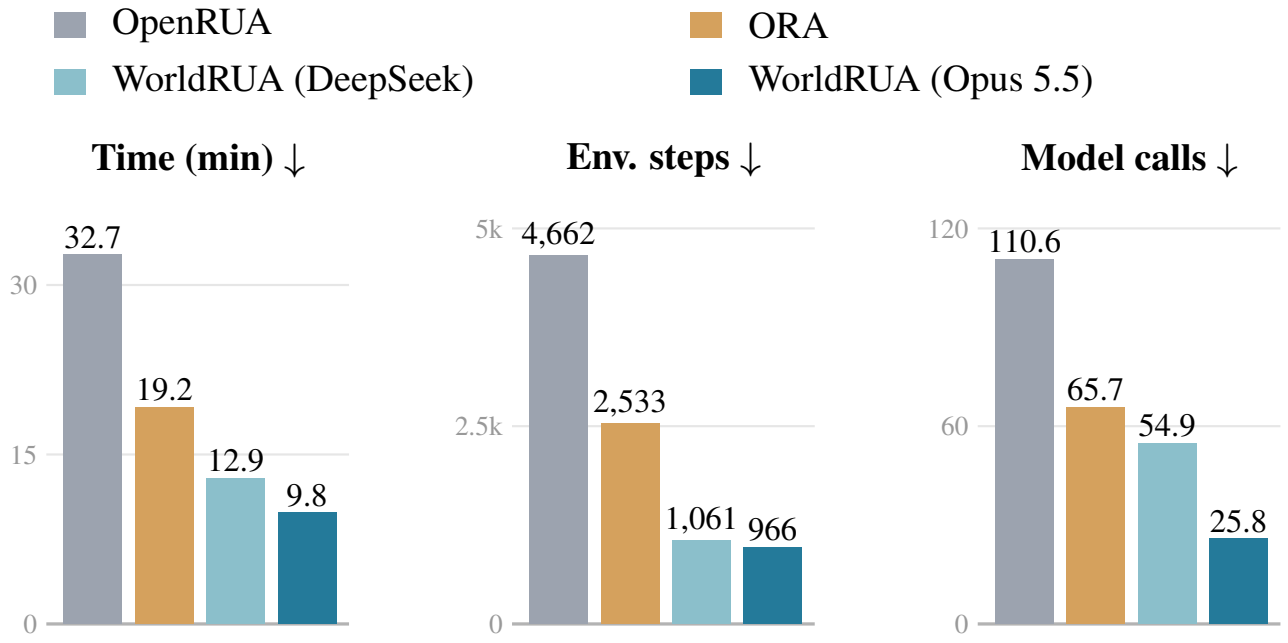
\captionof{figure}{\textbf{LIBERO-PRO (LIBERO-10) efficiency.} Mean time, environment steps, and model calls per episode. OpenRUA and ORA use their official models, Opus~5 and DeepSeek. Lower is better.}
\label{fig:libero_efficiency}
\end{minipage}
\end{table*}

\subsection{Active perception}
\label{sec:active}

An undecided step means that $\W$ is too uncertain about some entity. The next frame from a fixed camera rarely fixes this. The agent instead goes and looks.

\para{What to look at.}
\method tells the agent which entity is in doubt and how precise it must become for the step to be decided,
\begin{equation}
  \sigma^\star_j = h_j/k - \sigma_r - \sigma_{\mathrm{held}} .
  \label{eq:target}
\end{equation}
If $\sigma^\star_j$ is below what a close look can deliver, the step needs more room or a declared contact instead of a look.

\para{How to look.}
The agent decides. It can aim a free wrist camera at the entity from a chosen side and distance, carry a held object into a camera's view, or take a frame from a fixed camera. Each capture is fused into $\W$.

\para{What cannot be seen.}
Some space cannot be seen until an object is moved, such as the back of a mug. There, the agent guesses from common sense~\cite{kanizsa1979organization} and moves into the guessed space with a guarded motion that stops at the first resistance.

Perception thus follows the task. Looks are spent only where a decision depends on them.

\subsection{Persistent scene memory}
\label{sec:memory}

A scene outlasts a task. The shelf measured for the first book is the same shelf for the twentieth. \method keeps what the agent learns in a scene in three parts.

\para{The robot as it is.}
A robot's description lists the joint ranges it allows, not always what happens within them. On our platform, the forearm meets the upper arm well inside the declared range. Once per scene, a check-up drives each joint through its range with the contact guard on and records the real limits, which then bound every later plan.

\para{The workspace.}
$\W$ is kept between tasks. A new task checks it against one head-camera frame. Entities that agree need not be looked at again, entities that have moved are re-posed, and new ones are added.

\para{The notebook.}
What the agent learns beyond any one task is written down in prose, such as how to grasp a slender object with this gripper or which camera sees which part of the workspace well. The agent adds to it at the end of a task and reads it at the start of the next.

Later tasks inherit all three parts. The cost of a task therefore depends on what has changed in the scene, not on its size.

\section{Experiments}
\label{sec:experiments}

We test whether rehearsing in a world model serves a robot-use agent better than trial and error on the robot. \Cref{sec:main} compares \method with robot-use agents (RUAs) that keep no model, first in success and then in cost, and \cref{sec:real} moves to a physical robot. \Cref{sec:analysis} then analyzes where the gains come from.

\subsection{Experimental setup}
\label{sec:setup}

\para{Evaluation benchmarks.}
We evaluate \method on two simulated benchmarks and on a real robot.

\emph{Simulation.}
(1)~\emph{RoboTwin~2.0}~\cite{chen2025robotwin2} has 50 dual-arm tasks for the Agilex-Aloha platform, each in a clean and a randomized scene.
(2)~\emph{LIBERO-PRO}~\cite{zhou2025liberopro} perturbs the LIBERO tasks on a Franka arm. We use its LIBERO-10 suite of ten long-horizon tasks under its position perturbation (\texttt{libero\_10\_swap}), which relocates the objects in the scene.

\emph{Real robot.} We deploy on a physical dual-arm ARX~X5 with overhead and wrist RGB-D cameras across three representative multi-stage tasks: long-horizon pipetting, egg placement, and block stacking (\cref{tab:real}).

\para{Baselines.}
Our baselines are two open RUAs, OpenRUA~\cite{chu2026openrua} and ORA~\cite{ora2026}. Both follow the act, observe, and correct loop and keep no model of the scene, so the comparison sets an agent with a world model against agents without one. We run each from its official code with its official agent model, Claude Code with Opus~5 for OpenRUA and DeepSeek for ORA. We also run ORA with Opus~5.5, the model \method uses, which fixes the agent model between the two. \method itself runs with Opus~5.5 and with the same DeepSeek version as ORA. On LIBERO-PRO we add the trained policies from the benchmark's leaderboard: OpenVLA~\cite{kim2024openvla}, $\pi_0$~\cite{black2024pi0}, and $\pi_{0.5}$~\cite{black2025pi05}.

\para{Protocol.}
Each benchmark's own criteria decide success. On RoboTwin~2.0, every task runs with 5 fixed seeds in clean and in randomized scenes, 250 episodes each, with 30 minutes per episode. On LIBERO-PRO, each task runs 50 times as the benchmark prescribes, 500 episodes in total, with 40 minutes per episode. An episode that reaches its limit counts as a failure, and Time is the mean over all episodes, failed ones included. Agents receive the RGB-D streams and the task instruction. \method uses one system manual for all tasks and benchmarks, and outside \cref{sec:sessions} every episode starts with an empty model and notebook. In all tables, the World model column marks whether a method keeps a model of the scene and the Train.\ column whether it is trained on robot demonstrations; the best result is in bold and the second best underlined.

\subsection{Main results}
\label{sec:main}

\method with Opus~5.5 has the highest success rate on both benchmarks (\cref{tab:robotwin,tab:libero}) and the lowest cost (\cref{tab:robotwin,fig:libero_efficiency}).

\para{Success with the agent model fixed.}
\method succeeds more often than ORA when both use the same agent model. On RoboTwin~2.0, \method succeeds in 96.4\% of clean and 84.8\% of randomized episodes, and ORA with the same Opus~5.5 in 88.8\% and 81.2\% (\cref{tab:robotwin}). The agent model is identical in the two rows, so the 5.6 points between their averages come from the harness rather than the model. Put as failures, \method fails in 3.6\% of clean episodes, about a third of ORA's 11.2\%. On LIBERO-PRO (LIBERO-10) the two are closer, 82.0\% against 80.6\% (\cref{tab:libero}). The trained policies fail once the objects are relocated, and the best of them, $\pi_{0.5}$, succeeds in 8.0\% of episodes. Their competence is tied to the layouts in their data, whereas an agent reasons about the scene in front of it. Even the weakest agent, OpenRUA at 60.4\%, is more than 50 points above the best trained policy, a gap between paradigms that is larger than the gap among agents.

\para{A weaker agent model.}
The gain holds with a weaker agent model. With DeepSeek, \method reaches 77.0\% on RoboTwin~2.0 and 71.4\% on LIBERO-PRO, against 73.4\% and 66.4\% for ORA. The margin is widest in randomized scenes with DeepSeek, 73.6\% against 67.2\%, and in clean scenes with Opus~5.5, 96.4\% against 88.8\%. With DeepSeek, \method also exceeds OpenRUA with Opus~5 on both benchmarks. \Cref{sec:agent} examines how the two models use the harness.

\begin{table}[t]
  \centering
  \footnotesize
  \renewcommand{\arraystretch}{1.18}
  \setlength{\tabcolsep}{2.5pt}
  \caption{\textbf{RoboTwin~2.0.} Success rate (\%) in clean and randomized scenes, their mean, and the mean time per episode.}
  \label{tab:robotwin}
  \begin{tabular}{@{\hspace{3pt}}llccccc@{\hspace{3pt}}}
    \toprule
    Method & Agent model & \shortstack{World\\model} & Clean $\uparrow$ & Random $\uparrow$ & Avg $\uparrow$ & \shortstack{Time\\(min) \dn} \\
    \midrule
    OpenRUA & Opus~5 & \nomark & 78.8 & 64.0 & 71.4 & 20.4 \\
    \addlinespace[2pt]
    \multirow{2}{*}{ORA} & DeepSeek & \nomark & 79.6 & 67.2 & 73.4 & 16.7 \\
     & Opus~5.5 & \nomark & \underline{88.8} & \underline{81.2} & \underline{85.0} & 12.7 \\
    \midrule
    \rowcolor{citeblue!12}
     & DeepSeek & \yesmark & 80.4 & 73.6 & 77.0 & \underline{9.5} \\
    \rowcolor{citeblue!12}
    \multirow{-2}{*}{\textbf{\method}} & Opus~5.5 & \yesmark & \textbf{96.4} & \textbf{84.8} & \textbf{90.6} & \textbf{8.0} \\
    \bottomrule
  \end{tabular}
\end{table}

\para{Cost.}
Rehearsal moves trial and error off the robot, so the robot does less (\cref{fig:libero_efficiency}). On LIBERO-PRO with the same DeepSeek model, \method takes 1{,}061 environment steps per episode where ORA takes 2{,}533, 58\% fewer, and finishes in 12.9 minutes instead of 19.2, with 54.9 model calls instead of 65.7. Model calls thus fall by 16\% while environment steps fall by 58\%: the agent is consulted almost as often, but each call leads to about half as much robot motion (19 against 39 steps per call). RoboTwin~2.0 shows the same order (\cref{tab:robotwin}): episodes of \method average 8.0 minutes with Opus~5.5 and 9.5 with DeepSeek, against 12.7 and 16.7 for ORA and 20.4 for OpenRUA.

\begin{figure*}[t]
  \centering
  \includegraphics[width=\textwidth]{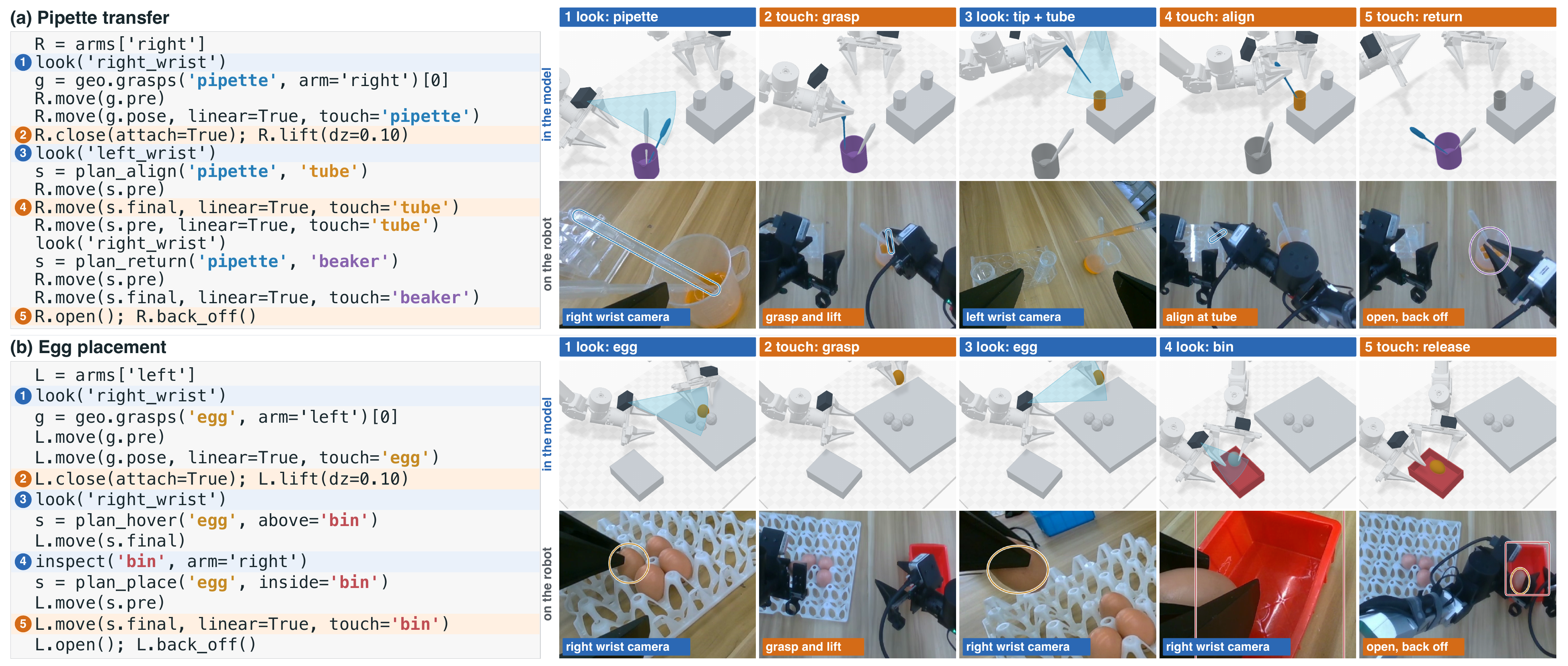}
  \caption{\textbf{Real-robot execution traces} for (a)~pipetting and (b)~egg placement. Left: the agent's program. Top rows: the world model $\W$ at each keyframe. Bottom rows: the robot at the same moment, seen by its cameras.}
  \label{fig:real}

  \medskip
  \begingroup\scriptsize
  \renewcommand{\arraystretch}{1.18}
  \setlength{\tabcolsep}{5.6pt}
  \captionof{table}{\textbf{Real-robot success rates (\%)}, 4 trials per task. Overall counts completions without human intervention. P1--P4: initial pipetting transfer, refill, second transfer, and tool return; E1--E4: sequential egg placements; B1--B4: colored block stacking.}
  \label{tab:real_world_results}\label{tab:real}
  \begin{tabular}{@{\hspace{3pt}}llc*{15}{c}@{\hspace{3pt}}}
    \toprule
    \multirow{2}{*}{Method} & \multirow{2}{*}{Agent model} & \multirow{2}{*}{\shortstack{World\\model}} & \multicolumn{5}{c}{Long-horizon pipetting} & \multicolumn{5}{c}{Egg placement} & \multicolumn{5}{c}{Block stacking}  \\
    \cmidrule(lr){4-8}\cmidrule(lr){9-13}\cmidrule(lr){14-18}
    & & & P1 & P2 & P3 & P4 & Overall & E1 & E2 & E3 & E4 & Overall & B1 & B2 & B3 & B4 & Overall  \\
    \midrule
    OpenRUA & Opus~5 & \nomark & 50 & 50 & 50 & 75 & 25 & 75 & 50 & 50 & 25 & 25 & 75 & 50 & 50 & 75 & 25  \\
    ORA & DeepSeek & \nomark & \textbf{75} & 50 & \underline{75} & 75 & \underline{50} & 75 & \textbf{75} & 50 & \underline{50} & 25 & 75 & \underline{75} & 50 & 75 & \underline{50}  \\
    \midrule
    \rowcolor{citeblue!12}
    \textbf{\method} & Opus~5.5 & \yesmark & \textbf{75} & \textbf{75} & \textbf{100} & \textbf{100} & \textbf{75} & \textbf{100} & \textbf{75} & \textbf{100} & \textbf{75} & \textbf{50} & \textbf{100} & \textbf{100} & \textbf{75} & \textbf{100} & \textbf{75}  \\
    \bottomrule
  \end{tabular}
  \endgroup
\end{figure*}

\subsection{Real-robot experiments}
\label{sec:real}

The same harness and manual run a physical robot without change. \method completes pipetting in 75\% of trials, egg placement in 50\%, and block stacking in 75\%, with no human intervention (\cref{tab:real_world_results}). ORA completes 50\%, 25\%, and 50\%, and OpenRUA 25\% of each. Both baselines run with their official agent models. When a subtask fails, we reset the scene and evaluate the later stages, so every subtask is scored over all four trials. \method is best or tied for best on every one of them. Counted per subtask, \method succeeds in 43 of 48 attempts, ORA in 32, and OpenRUA in 27. Errors compound over the four stages of a trial, which is why complete trials are rarer than subtask successes for every agent.

\Cref{fig:real} follows two of these runs. In each, the agent writes one program against the world model $\W$, which returns grasps and placements that are kinematically feasible. Before a tight contact, such as inserting the pipette into the tube in (a) or lowering the egg into the tray in (b), a wrist look sharpens the entity the next touch depends on, and the step runs once its rehearsal certifies the clearance. Through every look and touch, the model in the top rows stays in step with the scene in the bottom rows.

\section{Analysis}
\label{sec:analysis}

We examine where wrist views contribute to the model (\cref{sec:wm}), how different agents use rehearsal (\cref{sec:agent}), and what later tasks gain from scene memory (\cref{sec:sessions}).

\subsection{Foveated geometry and active perception}
\label{sec:wm}

\begin{figure*}[t]
  \centering
  \includegraphics[width=\textwidth,trim=0 7 0 0,clip]{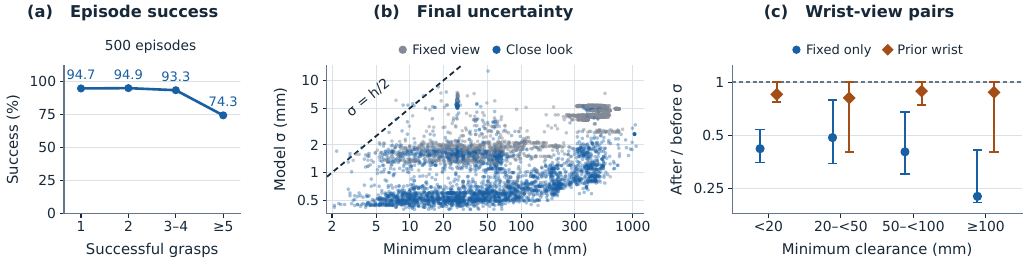}
  \caption{\textbf{Grasps and wrist views on LIBERO-PRO.} (a)~Success by number of successful grasps, including regrasps. (b)~Final uncertainty versus minimum clearance for 5,554 entities. The dashed line uses $k=2$. A bowl slipped and its position became unknown (task~3, seed~40). This additional case ($h=6.3$\,mm, $\sigma=55.65$\,mm) falls above the plotted range and is excluded from panel~(b) statistics. (c)~Median ratios by prior view history. Bars span the 25th to 75th percentiles.}
  \label{fig:analysis}
\end{figure*}

We analyze 500 LIBERO-PRO episodes on \texttt{libero\_10\_swap} (50 per task). This set contains 465 successes (93.0\%). We report it separately from the benchmark comparison in \cref{tab:libero}.

\para{Success by grasp count.}
\Cref{fig:analysis}a counts successful grasps and excludes releases. Success was 71/75 with one grasp, 242/255 with two, 126/135 with three or four, and 26/35 with five or more. Task mix and retries can both affect these counts. Of the 66 episodes with at least one plotted entity at $h<5$\,mm, 57 succeeded (86.4\%).

\para{Where wrist views contribute.}
In \cref{fig:analysis}b, an entity qualifies as a \emph{close look} if the wrist camera contributes at least 40 points and at least 10\% of its points. The remaining entities form the \emph{fixed view} group. Among plotted entities, 846/1,008 (83.9\%) met the criterion at $h<20$\,mm, compared with 914/2,594 (35.2\%) at $h\geq100$\,mm. A wrist view may include objects beyond its intended target. Median final $\sigma$ was 0.79\,mm in the close-look group ($n=3{,}176$) and 4.03\,mm in the fixed-view group ($n=2{,}378$).

Ten plotted entities lie above $\sigma=h/2$. Final $\sigma$ and minimum $h$ can refer to different times. The reference line also omits arm and payload uncertainty. These summaries alone cannot determine step feasibility (\cref{eq:target}).

\para{Change after a wrist view.}
\Cref{fig:analysis}c summarizes 1,227 paired observations from 301 episodes. Across all clearance bins, the median of $\sigma_{\rm after}/\sigma_{\rm before}$ was 0.412 for 857 pairs with only prior fixed views and 0.857 for 370 pairs with a prior wrist view. The first group had a lower median in each bin. These ratios measure changes in the model's uncertainty estimate. They do not measure localization error or establish how many views a task requires.

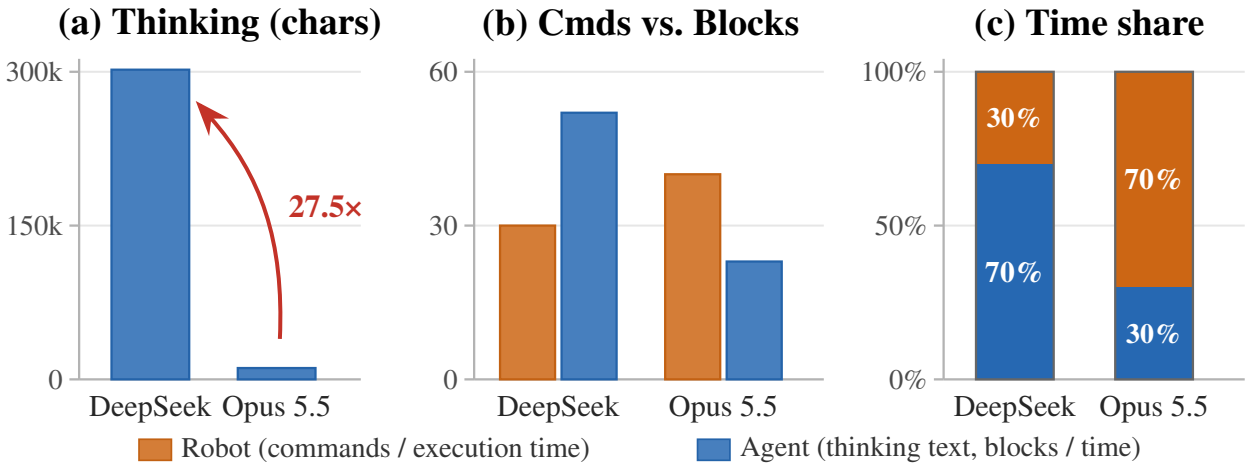
\begin{figure}[t]
  \centering
  \resizebox{\columnwidth}{!}{\begin{tikzpicture}[x=1cm, y=1cm, font=\sffamily]
  \providecolor{badred}{RGB}{195,50,40}

  \node[anchor=south, font=\fontsize{6.6}{7.8}\selectfont\bfseries, inner sep=0pt] at (1.35, 2.08) {(a) Thinking (chars)};
  \foreach \y in {0.95, 1.90}{
    \draw[black!10, line width=0.35pt] (0.48, \y) -- (2.22, \y);
  }
  \draw[black!30, line width=0.4pt] (0.48, 0) -- (2.22, 0);
  \draw[black!30, line width=0.4pt] (0.48, 0) -- (0.48, 1.98);
  \foreach \y/\val in {0/0, 0.95/150k, 1.90/300k}{
    \draw[black!30, line width=0.4pt] (0.42, \y) -- (0.48, \y);
    \node[anchor=east, font=\fontsize{5.0}{6}\selectfont, text=black!70, inner sep=1pt] at (0.42, \y) {\val};
  }
  \fill[imagcolor!85] (0.68, 0) rectangle (1.16, 1.913);
  \draw[imagcolor!95!black, line width=0.4pt] (0.68, 0) rectangle (1.16, 1.913);
  \node[anchor=north, font=\fontsize{5.3}{6.5}\selectfont, text=black!85, inner sep=2pt] at (0.92, -0.02) {DeepSeek};

  \fill[imagcolor!85] (1.46, 0) rectangle (1.94, 0.070);
  \draw[imagcolor!95!black, line width=0.4pt] (1.46, 0) rectangle (1.94, 0.070);
  \node[anchor=north, font=\fontsize{5.3}{6.5}\selectfont, text=black!85, inner sep=2pt] at (1.70, -0.02) {Opus~5.5};

  \draw[->, >=Stealth, line width=0.7pt, badred] (1.72, 0.25) to[bend right=22] node[pos=0.52, right=1pt, font=\fontsize{5.6}{6.6}\selectfont\bfseries, text=badred] {27.5\texttimes} (1.20, 1.72);

  \node[anchor=south, font=\fontsize{6.6}{7.8}\selectfont\bfseries, inner sep=0pt] at (3.95, 2.08) {(b) Cmds vs.\ Blocks};
  \foreach \y in {0.95, 1.90}{
    \draw[black!10, line width=0.35pt] (2.92, \y) -- (5.08, \y);
  }
  \draw[black!30, line width=0.4pt] (2.92, 0) -- (5.08, 0);
  \draw[black!30, line width=0.4pt] (2.92, 0) -- (2.92, 1.98);
  \foreach \y/\val in {0/0, 0.95/30, 1.90/60}{
    \draw[black!30, line width=0.4pt] (2.86, \y) -- (2.92, \y);
    \node[anchor=east, font=\fontsize{5.0}{6}\selectfont, text=black!70, inner sep=1pt] at (2.86, \y) {\val};
  }
  \fill[realcolor!85] (3.08, 0) rectangle (3.42, 0.95);
  \draw[realcolor!95!black, line width=0.4pt] (3.08, 0) rectangle (3.42, 0.95);
  \fill[imagcolor!85] (3.46, 0) rectangle (3.80, 1.647);
  \draw[imagcolor!95!black, line width=0.4pt] (3.46, 0) rectangle (3.80, 1.647);
  \node[anchor=north, font=\fontsize{5.3}{6.5}\selectfont, text=black!85, inner sep=2pt] at (3.44, -0.02) {DeepSeek};

  \fill[realcolor!85] (4.10, 0) rectangle (4.44, 1.267);
  \draw[realcolor!95!black, line width=0.4pt] (4.10, 0) rectangle (4.44, 1.267);
  \fill[imagcolor!85] (4.48, 0) rectangle (4.82, 0.728);
  \draw[imagcolor!95!black, line width=0.4pt] (4.48, 0) rectangle (4.82, 0.728);
  \node[anchor=north, font=\fontsize{5.3}{6.5}\selectfont, text=black!85, inner sep=2pt] at (4.46, -0.02) {Opus~5.5};

  \node[anchor=south, font=\fontsize{6.6}{7.8}\selectfont\bfseries, inner sep=0pt] at (6.72, 2.08) {(c) Time share};
  \foreach \y in {0.95, 1.90}{
    \draw[black!10, line width=0.35pt] (5.82, \y) -- (7.68, \y);
  }
  \draw[black!30, line width=0.4pt] (5.82, 0) -- (7.68, 0);
  \draw[black!30, line width=0.4pt] (5.82, 0) -- (5.82, 1.98);
  \foreach \y/\val in {0/0\%, 0.95/50\%, 1.90/100\%}{
    \draw[black!30, line width=0.4pt] (5.76, \y) -- (5.82, \y);
    \node[anchor=east, font=\fontsize{5.0}{6}\selectfont, text=black!70, inner sep=1pt] at (5.76, \y) {\val};
  }
  \fill[imagcolor] (6.02, 0) rectangle (6.50, 1.330);
  \node[font=\fontsize{5.2}{6.4}\selectfont\bfseries, text=white] at (6.26, 0.665) {70\%};
  \fill[realcolor] (6.02, 1.330) rectangle (6.50, 1.90);
  \node[font=\fontsize{4.9}{5.8}\selectfont\bfseries, text=white] at (6.26, 1.615) {30\%};
  \draw[black!60, line width=0.4pt] (6.02, 0) rectangle (6.50, 1.90);
  \node[anchor=north, font=\fontsize{5.3}{6.5}\selectfont, text=black!85, inner sep=2pt] at (6.26, -0.02) {DeepSeek};

  \fill[imagcolor] (6.88, 0) rectangle (7.36, 0.570);
  \node[font=\fontsize{4.9}{5.8}\selectfont\bfseries, text=white] at (7.12, 0.285) {30\%};
  \fill[realcolor] (6.88, 0.570) rectangle (7.36, 1.90);
  \node[font=\fontsize{5.2}{6.4}\selectfont\bfseries, text=white] at (7.12, 1.235) {70\%};
  \draw[black!60, line width=0.4pt] (6.88, 0) rectangle (7.36, 1.90);
  \node[anchor=north, font=\fontsize{5.3}{6.5}\selectfont, text=black!85, inner sep=2pt] at (7.12, -0.02) {Opus~5.5};

  \begin{scope}[shift={(0.85, -0.50)}]
    \fill[realcolor!85] (0, 0) rectangle (0.20, 0.13);
    \draw[realcolor!95!black, line width=0.3pt] (0, 0) rectangle (0.20, 0.13);
    \node[anchor=west, font=\fontsize{5.0}{6}\selectfont, text=black!80, inner sep=1.3pt] at (0.21, 0.065) {Robot (commands / execution time)};
    
    \fill[imagcolor!85] (3.45, 0) rectangle (3.65, 0.13);
    \draw[imagcolor!95!black, line width=0.3pt] (3.45, 0) rectangle (3.65, 0.13);
    \node[anchor=west, font=\fontsize{5.0}{6}\selectfont, text=black!80, inner sep=1.3pt] at (3.66, 0.065) {Agent (thinking text, blocks / time)};
  \end{scope}
\end{tikzpicture}}
  \caption{\textbf{The weaker model reasons more, not less.}  (a)~Median thinking text per episode: DeepSeek emits $27.5\times$ more characters than Opus~5.5. (b)~Physical commands remain comparable, while thinking blocks double. (c)~Deliberation rises from about 30\% to about 70\% of episode time.}
  \label{fig:thinking}
\end{figure}

\subsection{Rehearsal as a search space across agent models}
\label{sec:agent}

\method supports agent models of very different capability. Replacing Opus~5.5 with the weaker open-weights DeepSeek preserves about 85\% of the success rate on both RoboTwin and LIBERO-PRO, and \method stays ahead of ORA under the same model (\cref{tab:robotwin,tab:libero}). This raises a natural question: if the weaker model is less capable, where does the capability gap go?

The answer is that the gap moves from the robot into the agent's thinking. Physical execution barely changes: per episode, DeepSeek issues about 30 robot commands against 30--50 for Opus~5.5, and on LIBERO-PRO its environment steps rise by only a tenth (\cref{fig:libero_efficiency}). Reasoning, by contrast, grows sharply. DeepSeek produces a median of 302k characters of thinking per episode against 11k for Opus~5.5 ($27\times$), makes about twice the model calls, and spends 60--78\% of episode time deliberating against about 30\% (\cref{fig:thinking}a,c). The weaker model reasons more, not less.

This conversion is what the world model provides. The weaker model forms worse spatial hypotheses: it repeatedly re-derives camera frames and object identities that Opus~5.5 resolves at once. Without a world model, a wrong hypothesis can only be exposed by acting on it: ORA with the same DeepSeek model takes 2.4$\times$ the environment steps of \method on LIBERO-PRO (\cref{fig:libero_efficiency}). In \method, every program is rehearsed in $\W$ before the arm moves (\cref{eq:rho}), so a wrong hypothesis fails in rehearsal, is discarded, and is revised. Rehearsal thus makes the world model a backtrackable search space, and the weaker model makes up for poorer one-shot intuition by searching it longer.

The two models use this search space differently (\cref{fig:thinking}b). DeepSeek emits 52 thinking blocks for about 30 commands, testing the task in small, conservative steps. Opus~5.5 emits 23 blocks for 30--50 commands, committing to longer sequences and adapting from physical feedback. In both cases, a failed attempt costs thinking time rather than a physical mistake.

\subsection{Persistent scene memory across sessions}
\label{sec:sessions}

\begin{figure}[t]
  \centering
  \begin{tikzpicture}
\begin{axis}[
    width=0.97\linewidth, height=2.65cm,
    xmin=0.5, xmax=20.5, ymin=0, ymax=10,
    xtick={1,5,10,15,20}, ytick={0,2,4,6,8,10},
    xlabel={Episode in sequence}, ylabel={Time per task (min)},
    label style={font=\scriptsize}, tick label style={font=\scriptsize},
    ylabel style={yshift=-3pt}, xlabel style={yshift=2pt},
    grid=major, grid style={black!10},
    legend columns=3,
    legend style={font=\scriptsize, at={(0.5,1.04)}, anchor=south, draw=none, inner sep=1pt, /tikz/every even column/.append style={column sep=2pt}},
    legend cell align=left,
  ]
  \addplot[imagcolor, line width=1pt, mark=*, mark size=1.3pt] coordinates {
    (1,8.6) (2,7.8) (3,7.1) (4,6.5) (5,6.1) (6,5.7) (7,5.4) (8,5.2) (9,5.1) (10,5.0)
    (11,4.9) (12,4.9) (13,4.8) (14,4.8) (15,4.7) (16,4.8) (17,4.7) (18,4.8) (19,4.7) (20,4.8)};
  \addlegendentry{full}
  \addplot[realcolor, line width=0.9pt, densely dotted, mark=triangle*, mark size=1.5pt, mark options={solid}] coordinates {
    (1,8.6) (2,7.9) (3,7.5) (4,7.2) (5,7.0) (6,6.9) (7,6.8) (8,6.8) (9,6.7) (10,6.6)
    (11,6.7) (12,6.5) (13,6.6) (14,6.5) (15,6.6) (16,6.5) (17,6.4) (18,6.6) (19,6.5) (20,6.5)};
  \addlegendentry{robot}
  \addplot[black!60, line width=0.9pt, dashed, mark=square*, mark size=1.2pt, mark options={solid}] coordinates {
    (1,8.6) (2,8.4) (3,8.7) (4,8.2) (5,8.5) (6,8.3) (7,8.4) (8,8.6) (9,8.2) (10,8.5)
    (11,8.3) (12,8.4) (13,8.2) (14,8.5) (15,8.3) (16,8.2) (17,8.4) (18,8.1) (19,8.3) (20,8.2)};
  \addlegendentry{none}
\end{axis}
\end{tikzpicture}
  \caption{\textbf{Scene memory in real-robot deployment.} Minutes per episode over 20 sequential tasks in one physical workspace under three persistence regimes: \textit{none} rebuilds the world model from scratch in every episode; \textit{robot} retains only the measured joint limits; \textit{full} additionally retains the workspace fixtures and object geometries.}
  \label{fig:memory}
\end{figure}
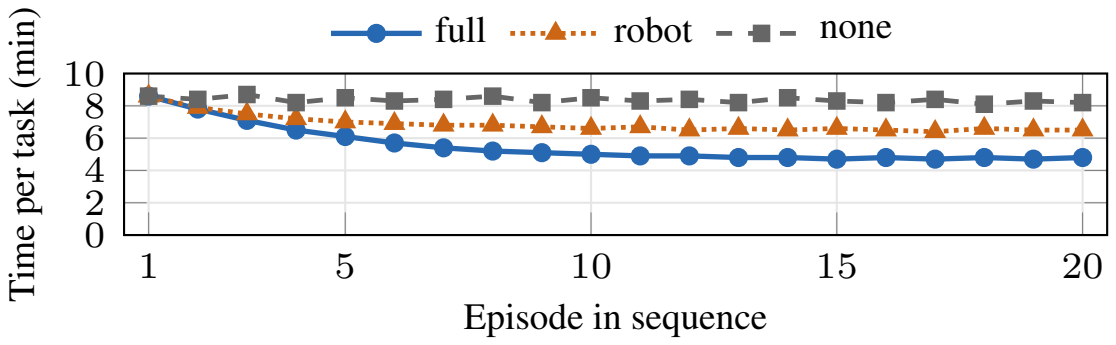

A physical workspace outlasts any single task. Robot-use agents without a world model start every task from raw observations, so knowledge gathered in one episode is lost in the next. In \method, the world model persists across tasks (\cref{sec:memory}): measured joint limits, static fixtures, and object geometries acquired in earlier episodes serve as a grounded prior for later ones, which need only verify and update the parts of the scene that have changed.

We measure this effect with an ablation over 20 sequential real-robot tasks in a single workspace (\cref{fig:memory}), adding persistent components one at a time. Without memory, per-episode time stays flat, averaging 8.3 minutes from the eleventh task onward. Retaining the measured joint limits reduces this to 6.5 minutes, since plans no longer stop at kinematic boundaries that the robot description does not declare. Additionally retaining the workspace and object geometries reduces it to 4.8 minutes, \MemSpeedup faster than without memory, as later tasks re-verify existing entities against a single head-camera frame instead of looking at them again. The gains saturate within the first ten tasks, after which the cost of an episode reflects what has changed in the scene rather than its size. Scene memory thus turns the world model from a per-task cost into an amortized asset.

\section{Conclusion}
\label{sec:conclusion}

We asked who should build the world model of a robot-use agent, and how much of it. In \method, the agent grows it as it acts: precise where the next touch needs it, rough elsewhere, and kept with the scene. Every program is rehearsed there before the arm moves. With the agent model fixed, it succeeds in \SRours of RoboTwin~2.0 episodes, against \SRrua for the strongest agent without a world model. It also takes less time and fewer robot steps, and the same harness runs a real robot. With scene memory, later tasks finish \MemSpeedup faster.

{
    \small
    \bibliographystyle{ieeenat_fullname}
    \bibliography{refs}
}

\clearpage
\appendix
\section*{Appendix}

This appendix has six parts: system details (\cref{app:system}), scene memory (\cref{app:memory}), statistics of rehearsal (\cref{app:stats}), additional baselines (\cref{app:baselines}), ablations (\cref{app:ablation}), and evaluation details (\cref{app:eval}).

\section{System Details}
\label{app:system}

This section gives what \cref{sec:method} leaves out: the calls an agent can make, how $\W$ is built, its parameters, how a step is judged, the solvers behind the queries, the report, and the manual.

\subsection{Interfaces}
\label{app:interfaces}

A program is plain Python that runs inside the harness. It reaches the robot through the three interfaces of \cref{sec:overview}, and \cref{tab:app_api} lists their calls. Programs do not hard-code poses. They ask \texttt{model} for them when they run. \Cref{fig:pipeline} writes these calls in short form: \texttt{model.grasp} and \texttt{model.place} are the grasp and the placement query, and \texttt{look(book)} is a look at the named entity. The programs of \cref{fig:real} are as the agent wrote them. There the grasp query is \texttt{geo.grasps}, and the placement queries are \texttt{plan\_align}, \texttt{plan\_hover}, \texttt{plan\_place}, and \texttt{plan\_return}.

\begin{table}[h]
  \centering
  \footnotesize
  \renewcommand{\arraystretch}{1.15}
  \setlength{\tabcolsep}{3pt}
  \caption{\textbf{The three interfaces.} $T$ is a pose of the tool centre point.}
  \label{tab:app_api}
  \begin{tabular}{@{}l>{\raggedright\arraybackslash}p{2.35cm}>{\raggedright\arraybackslash}p{4.2cm}@{}}
    \toprule
    & Call & What it does \\
    \midrule
    \texttt{arms} & \texttt{move(T)} & Free move to $T$; the harness chooses the path \\
    & \texttt{move(T, linear=True)} & Straight line to $T$ \\
    & \texttt{touch=}name & Declares the entity this move is meant to contact; it is left out of the clearance check \\
    & \texttt{guard=True} & Stops at the first resistance; for space no camera has seen \\
    & \texttt{close()}, \texttt{open()} & Close or open the gripper; each counts as a touch \\
    & \texttt{lift()}, \texttt{back\_off()} & Straight up after a grasp; straight away after a release \\
    \midrule
    \texttt{model} & entity state & Points, centre, size, and $\sigma$ of an entity \\
    & entity features & Box, cylinder, open container and its free spots, handle, plane, rod, hole \\
    & \texttt{grasps(e)} & Reachable grasps of entity $e$, best first, each with an approach pose and a grasp pose \\
    & \texttt{plan\_*(e, t)} & Placement of the held entity $e$ at target $t$: an approach pose and a final pose that bring a feature of $e$ onto a feature of $t$ \\
    \midrule
    \texttt{look} & \texttt{look(camera)} & Captures from the chosen camera and fuses the frame into $\W$ \\
    & \texttt{inspect(e, arm)} & A free arm aims its wrist camera at entity $e$ and captures \\
    \bottomrule
  \end{tabular}
\end{table}

\subsection{Building the world model}
\label{app:build}

$\W$ is built from the RGB-D frames of the robot's cameras. Each look updates it in six steps.

\begin{enumerate}
  \item \emph{Back-projection.} Depth pixels become world points through the camera's intrinsics and pose. Points on the robot itself are dropped, and points on a held object are tracked with the hand.
  \item \emph{Carving.} An old point that lies between the camera and the surface it now sees marks space that has become empty. It is removed.
  \item \emph{Fusion.} New points are merged with the old ones, and each point keeps the closest range from which it was seen. The closest range over an entity is the $z_i$ of \cref{eq:sigma}.
  \item \emph{Segmentation.} The supporting surface is removed, and the remaining points are clustered by distance. Each cluster is an entity. Distance can split one object into several clusters, so SAM\,2~\cite{ravi2024sam2} is prompted on the image with each pair of neighbouring clusters. If one mask covers both, they are joined.
  \item \emph{Identity.} Each cluster inherits the number, name, and features of the entity it overlaps most in the previous model. A cluster without a match is a new entity. An entity without a cluster is marked missing.
  \item \emph{Features.} An entity the agent names is fitted with parametric features. Every later look refits them.
\end{enumerate}

The points of $\W$ are observed points. Where no camera has seen, the shape of an entity is inferred: a fitted feature extends it, or the agent guesses from common sense. A guarded move tests the guess (\cref{sec:active}).

\subsection{Uncertainty and parameters}
\label{app:params}

\Cref{tab:app_params} gives the main evaluation settings for \cref{eq:rho,eq:sigma,eq:target}. $\beta_0$ and $\beta_1$ come from the depth camera data sheet on each platform. \Cref{fig:analysis}b uses $k=2$ for its reference line.

\begin{table}[h]
  \centering
  \footnotesize
  \renewcommand{\arraystretch}{1.12}
  \setlength{\tabcolsep}{5pt}
  \caption{\textbf{Margin and uncertainty parameters} for the main evaluation.}
  \label{tab:app_params}
  \begin{tabular}{@{}llr@{}}
    \toprule
    Symbol & Meaning & Value \\
    \midrule
    $k$ & Confidence factor & 2 \\
    $\beta_0$, $\beta_1$ & Depth error of the camera & data sheet \\
    $\sigma_r$ & Arm kinematics and calibration error & 0.1\,mm \\
    $\sigma^{\mathrm{touch}}$, grasp & Added when a gripper closes & 4\,mm \\
    $\sigma^{\mathrm{touch}}$, release & Added when a gripper opens & 3\,mm \\
    \bottomrule
  \end{tabular}
\end{table}

Contacts and looks change $\sigma^{\mathrm{touch}}$ by two rules.
\begin{itemize}
  \item A close or an open first applies the expected outcome to the object, then adds the touch term of \cref{tab:app_params}.
  \item A look at the object re-registers it with ICP~\cite{besl1992method} and sets $\sigma^{\mathrm{touch}}$ to the registration residual. For a held object, registration starts from several rotations about the closing axis of the gripper, because a pinched object pivots there.
\end{itemize}

\subsection{Judging a step}
\label{app:verdict}

A program is first rehearsed in $\W$. $\W$ is then restored to its state before the rehearsal, and the robot executes the steps that the rehearsal approves.

\para{Clearance.}
Along the path of a step, we take the distance from the moving arm, and from any object in its hand, to every entity. The clearance $h_j$ is the smallest distance to entity $j$ on the path.

\para{Intended contacts.}
An entity that the step declares with \texttt{touch} is left out of the check. Every other entity is still judged. The pose of the contact comes from a query on the geometry of the declared entity, so a tight contact is preceded by a close look at it (\cref{fig:real}).

\para{Verdict.}
The step is \textsc{feasible} if every $h_j$ exceeds its margin $\rho_j$ (\cref{eq:rho}), \textsc{infeasible} if some $h_j$ is negative, and \textsc{undecided} otherwise.

\para{Execution.}
The robot runs the steps before the first one that is not feasible. Steps after a look are only forecasts during rehearsal. Once the robot has taken that look, each of them is planned and judged again against $\W$ as it then stands.

\subsection{Solvers}
\label{app:solvers}

The geometric queries of \texttt{model} are answered by solvers, so the agent does not compute poses itself.

\para{Grasps.}
Grasps come from a parallel-jaw pinch test on the points of an entity. At sampled anchor points the test tries 25 approach directions: one straight down, twelve horizontal, and twelve tilted. A candidate survives if something graspable lies between the open fingers and the fingers themselves lie in free space. Candidates whose fingers stay in space a camera has seen empty come first. A grasp that reaches into unseen space is approached with a guarded move (\cref{sec:active}).

\para{Kinematics and paths.}
Inverse kinematics and free moves use cuRobo~\cite{sundaralingam2023curobo}, batched on the GPU. A linear move interpolates in Cartesian space.

\para{Choosing a path.}
When several paths reach the target, they are ranked by verdict: feasible before undecided, undecided before infeasible. The verdict of the step is that of the best path.

\para{Placement.}
A placement query searches over the arm, the grasp, and the spin about the target axis. It returns an approach pose and a final pose, and the last segment is a straight line along the target axis.

\subsection{The report}
\label{app:report}

Every run returns two blocks of text: the rehearsal, and how far the robot got. Below is the format, for the program of \cref{fig:pipeline}, which places a book in a rack, with the values of \cref{tab:app_params}. Both objects have been seen by the head camera only, with $\sigma{=}3.3$\,mm. With an empty hand the margin to the rack is 6.8\,mm. The grasp raises the book to $\sigma{=}7.3$\,mm, and the look that follows brings it to 1.2\,mm. The margin of the insertion is then 9.2\,mm against 6.0\,mm of clearance, so the step is undecided. \Cref{eq:target} gives the precision the rack must reach, 1.7\,mm.

{\scriptsize
\begin{verbatim}
REHEARSAL steps=5 certified=2
 0 move  grasp   FEASIBLE   touch book; rack 31.0/6.8
 1 close         FEASIBLE   grasped book, sigma 7.3
 2 look  book    (the steps below are forecasts)
 3 move  place   UNDECIDED  rack 6.0/21.4
 4 open
REAL ran_steps=3 (program has 5)
 2 look  book    book sigma 1.2
 3 move  place   UNDECIDED  rack 6.0/9.2
   QUERY rack: clearance 6.0 < margin 9.2 mm;
         sigma now 3.3 mm, needs <= 1.7 mm
\end{verbatim}
}

\begin{itemize}
  \item Each step has one line: the operation, the verdict, and the tightest clearances with their margins, in millimetres.
  \item Steps after a look are forecasts in the \texttt{REHEARSAL} block. The \texttt{REAL} block judges them again once the robot has taken the look.
  \item An undecided step carries a \texttt{QUERY}. It names the entity, the shortfall, and the precision the entity must reach (\cref{eq:target}).
  \item An infeasible step carries a \texttt{REASON} that names the entity it collides with.
  \item The \texttt{REAL} block says how many steps the robot ran and why the program stopped.
\end{itemize}

\subsection{The manual}
\label{app:manual}

One manual serves all tasks and benchmarks. It has four parts.

\begin{enumerate}
  \item \emph{The rule.} A touch adds uncertainty, a look removes it, and the robot runs a program only as far as its steps are feasible. The manual states what each verdict means and what to do about it.
  \item \emph{Commands.} Query the robot and its cameras, look, name an entity and fit its features, rehearse a program, rehearse and then execute it, and view $\W$ from the top and the front.
  \item \emph{Names in a program.} The three interfaces of \cref{tab:app_api}, with the conventions for frames and poses.
  \item \emph{How to work.} Look, then name. Let the solvers search instead of guessing poses. Write the task as one program. $\W$ can expect the outcome of a contact but cannot certify it, so a look follows each grasp or release that a later step depends on. Look where the model does not know. After a stop, continue from the state the robot is in.
\end{enumerate}

\section{Scene Memory}
\label{app:memory}

Memory belongs to the scene, not to a task (\cref{sec:memory}). As long as the robot works in one scene, it keeps one $\W$ and adds to it. The work may be one long task or many tasks in a row. Either way, each stage starts from the model the last one left. Three things carry over.

\begin{itemize}
  \item \emph{Identity.} Once an entity is named, its number and name stay. Later programs refer to it by the same name.
  \item \emph{Precision.} An entity keeps the closest range from which it was seen. Once looked at closely, it keeps its small $\sigma$ until it is touched.
  \item \emph{Features.} Fitted features stay with the entity and are refitted after every look.
\end{itemize}

When the next task begins, or the next stage of a long one, one head-camera frame checks $\W$. Each cluster of the new frame is compared with the entities of $\W$, with the four outcomes of \cref{tab:app_recheck}. Only what has changed needs a new look, so the cost of the work follows the changes in the scene, not its size.

\begin{table}[h]
  \centering
  \footnotesize
  \renewcommand{\arraystretch}{1.15}
  \setlength{\tabcolsep}{3pt}
  \caption{\textbf{Checking $\W$ against one head-camera frame.}}
  \label{tab:app_recheck}
  \begin{tabular}{@{}l>{\raggedright\arraybackslash}p{3.9cm}>{\raggedright\arraybackslash}p{2.75cm}@{}}
    \toprule
    Outcome & Evidence & Action \\
    \midrule
    Agrees & The cluster coincides with an entity & Kept; no look needed \\
    Moved & The cluster overlaps an entity only in part; or a named entity is gone from its place and an unmatched cluster matches its geometry & Name kept, pose updated, features refitted \\
    New & No entity matches the cluster & Added to $\W$ \\
    Missing & A named entity has no cluster & Marked missing and reported to the agent \\
    \bottomrule
  \end{tabular}
\end{table}

\section{Rehearsal in Numbers}
\label{app:stats}

We count what rehearsal does over the 500 RoboTwin~2.0 episodes of \method with Opus~5.5 (\cref{tab:robotwin}). \Cref{tab:app_stats} gives the totals.

\begin{table}[h]
  \centering
  \footnotesize
  \renewcommand{\arraystretch}{1.12}
  \setlength{\tabcolsep}{6pt}
  \caption{\textbf{Rehearsal over the 500 RoboTwin~2.0 episodes} of \method with Opus~5.5. A wrist look is a look for which an arm moves its wrist camera.}
  \label{tab:app_stats}
  \begin{tabular}{@{}lrr@{}}
    \toprule
    & Count & Share \\
    \midrule
    Programs & 3{,}892 & \\
    \quad feasible throughout & 2{,}124 & 54.6\% \\
    \quad infeasible & 833 & 21.4\% \\
    \quad undecided & 188 & 4.8\% \\
    \quad stopped in rehearsal & 747 & 19.2\% \\
    \midrule
    Rehearsed steps & 26{,}000 & \\
    \quad feasible & 24{,}774 & 95.3\% \\
    \quad infeasible & 903 & 3.5\% \\
    \quad undecided & 323 & 1.2\% \\
    \midrule
    Looks & 4{,}672 & \\
    \quad wrist looks & 844 & 18.1\% \\
    \bottomrule
  \end{tabular}
\end{table}

\para{Program outcomes during rehearsal.}
An episode takes 7.8 programs on average. Of 3{,}892 programs, 833 were judged infeasible, 188 were undecided, and 747 stopped during rehearsal. Of the 2{,}854 programs submitted for execution, 731 did not move the robot at all.

\para{Faults are local.}
95.3\% of the rehearsed steps are feasible. The 1{,}021 programs judged infeasible or undecided hold 1{,}226 such steps, 1.2 each, and the report names them.

\para{A coarse model is usually enough.}
Only 323 of 26{,}000 steps are undecided, and they occur in 177 of the 500 episodes. For every other step, the uncertainty left in $\W$ cannot change the verdict, which is what plan sufficiency asks for (\cref{sec:sufficiency}).

\para{Few looks move an arm.}
An episode takes 9.3 looks. They come where $\W$ cannot certify what follows: after a contact, whose outcome $\W$ can only expect, and before a step whose geometry is in doubt. Most are frames from a camera where it stands. For 1.7 looks per episode an arm moves its wrist camera, and 140 episodes need no such look at all.

\section{Additional Baselines}
\label{app:baselines}

\Cref{tab:robotwin,tab:libero} compare \method with robot-use agents under the models of \cref{sec:setup}. Here we add two sets of baselines on both benchmarks, under the same protocol. The first is OpenRUA~\cite{chu2026openrua} with the two agent models of \method, Opus~5.5 and DeepSeek, in place of its official Opus~5. DeepSeek, here and in the main text, is DeepSeek v4.1-Flash. The second is three zero-shot systems of other kinds, all with Opus~5.5. CaP-X~\cite{fu2026capx} writes robot programs over hand-built perception and control interfaces. VoxPoser~\cite{huang2023voxposer} has a language model compose 3D value maps and plans motions over them. TiPToP~\cite{shen2026tiptop} reconstructs the objects once, plans with a task and motion planner, and executes the plan open loop.

\para{Setup.}
All baselines follow the protocol of \cref{sec:setup}. They run the tasks, seeds, and instructions of \cref{tab:robotwin,tab:libero}, with one rollout per episode, 30 minutes on RoboTwin~2.0 and 40 on LIBERO-PRO. The benchmark's own check decides success. A failed policy, a missing plan, and a reached limit all count as failures, and Time averages over all episodes. Each system receives the task instruction, the RGB-D frames, the camera calibration, and the robot's own state. The object states of the simulator stay with the environment. OpenRUA runs from its official code with the agent model replaced. The other three keep their original pipelines and use Opus~5.5, in the configuration of \method, as their language model. VoxPoser and TiPToP reach it through Claude Code, and CaP-X through the Messages API.

\begin{itemize}
  \item \emph{CaP-X} keeps its multi-turn executor with the upstream limit of ten turns, Contact-GraspNet~\cite{sundermeyer2021contact} for grasps, its box fitting, and PyRoki~\cite{kim2025pyroki} for kinematics. Opus~5.5 locates the objects, SAM\,2 segments them, and their point clouds come from RGB-D. The generated code can query observations, the end-effector pose, object point clouds, and grasp candidates, and it calls \texttt{goto\_pose} and the gripper. On LIBERO-PRO it drives the 7-joint Franka Panda. On RoboTwin~2.0 it drives the two 6-joint arms of the Agilex-Aloha and picks the active one with \texttt{select\_arm}, while the other arm holds its pose and its grasp.
  \item \emph{VoxPoser} keeps its hierarchy of language model programs, its voxel value maps, its path planner, and its controller. Opus~5.5 and SAM\,2 locate and segment the objects, and the point clouds and normals from RGB-D feed its object queries. End-effector waypoints and gripper commands go to the Panda on LIBERO-PRO, with PyRoki for pose moves, and to the Aloha on RoboTwin~2.0, where the programs choose the arm with \texttt{select\_arm}.
  \item \emph{TiPToP} keeps SAM\,2, M2T2~\cite{yuan2023m2t2} for grasps, its scene reconstruction, and cuTAMP~\cite{shen2025cutamp} for planning. Opus~5.5 locates the objects and writes the task predicates. Planning has 60 seconds, 256 particles, and 500 optimization steps per plan skeleton. The input is the head RGB-D frame with the calibration and the kinematics of the robot. On LIBERO-PRO it executes joint trajectories and gripper actions on the Panda. On RoboTwin~2.0 Opus~5.5 chooses one arm per episode, and TiPToP plans and executes for that arm.
\end{itemize}

\begin{table}[h]
  \centering
  \footnotesize
  \renewcommand{\arraystretch}{1.15}
  \setlength{\tabcolsep}{3.2pt}
  \caption{\textbf{Additional baselines on RoboTwin~2.0.} Success rate (\%) and mean time per episode. ORA and \method are repeated from \cref{tab:robotwin}.}
  \label{tab:app_baselines}
  \begin{tabular}{@{}llcccc@{}}
    \toprule
    Method & Agent model & Clean $\uparrow$ & Random $\uparrow$ & Avg $\uparrow$ & \shortstack{Time\\(min) \dn} \\
    \midrule
    TiPToP & Opus~5.5 & 10.4 & 8.8 & 9.6 & 0.9 \\
    VoxPoser & Opus~5.5 & 19.6 & 15.6 & 17.6 & 3.1 \\
    CaP-X & Opus~5.5 & 39.6 & 33.6 & 36.6 & 4.5 \\
    \addlinespace[2pt]
    \multirow{2}{*}{OpenRUA} & DeepSeek & 36.0 & 30.0 & 33.0 & 24.3 \\
     & Opus~5.5 & 82.4 & 65.6 & 74.0 & 20.0 \\
    \midrule
    ORA & Opus~5.5 & 88.8 & 81.2 & 85.0 & 12.7 \\
    \rowcolor{citeblue!12}
     & DeepSeek & 80.4 & 73.6 & 77.0 & 9.5 \\
    \rowcolor{citeblue!12}
    \multirow{-2}{*}{\textbf{\method}} & Opus~5.5 & \textbf{96.4} & \textbf{84.8} & \textbf{90.6} & 8.0 \\
    \bottomrule
  \end{tabular}
\end{table}

\begin{table}[h]
  \centering
  \footnotesize
  \renewcommand{\arraystretch}{1.15}
  \setlength{\tabcolsep}{3.2pt}
  \caption{\textbf{Additional baselines on LIBERO-PRO (LIBERO-10).} Success rate (\%) and mean time, environment steps, and model calls per episode. \method is repeated from \cref{tab:libero,fig:libero_efficiency}.}
  \label{tab:app_baselines_libero}
  \begin{tabular}{@{}llcccc@{}}
    \toprule
    Method & Agent model & SR $\uparrow$ & \shortstack{Time\\(min) \dn} & \shortstack{Env.\\steps \dn} & \shortstack{Model\\calls \dn} \\
    \midrule
    TiPToP & Opus~5.5 & 0.0 & 1.4 & 831 & 1.0 \\
    VoxPoser & Opus~5.5 & 3.4 & 5.5 & 2{,}871 & 42.7 \\
    CaP-X & Opus~5.5 & 16.6 & 12.3 & 5{,}586 & 52.9 \\
    \addlinespace[2pt]
    \multirow{2}{*}{OpenRUA} & DeepSeek & 46.6 & 35.5 & 5{,}061 & 111.6 \\
     & Opus~5.5 & 63.6 & 31.1 & 4{,}452 & 106.5 \\
    \midrule
    \rowcolor{citeblue!12}
     & DeepSeek & 71.4 & 12.9 & 1{,}061 & 54.9 \\
    \rowcolor{citeblue!12}
    \multirow{-2}{*}{\textbf{\method}} & Opus~5.5 & \textbf{82.0} & 9.8 & 966 & 25.8 \\
    \bottomrule
  \end{tabular}
\end{table}

\para{OpenRUA with the same models.}
With Opus~5.5, OpenRUA succeeds in 74.0\% of RoboTwin~2.0 episodes and 63.6\% of LIBERO-PRO episodes, a little above the 71.4\% and 60.4\% of its official Opus~5 and against 90.6\% and 82.0\% for \method (\cref{tab:app_baselines,tab:app_baselines_libero}). With DeepSeek it falls to 33.0\% and 46.6\%, against 77.0\% and 71.4\%. On RoboTwin~2.0 the gap to \method widens with the weaker model, from 16.6 to 44.0 points. On LIBERO-PRO OpenRUA stays 18.4 and 24.8 points behind.

\para{Other zero-shot systems.}
With Opus~5.5, all three systems have lower success rates than OpenRUA and \method on both benchmarks. CaP-X succeeds in 36.6\% of RoboTwin~2.0 episodes, VoxPoser in 17.6\%, and TiPToP in 9.6\%. On LIBERO-PRO they succeed in 16.6\%, 3.4\%, and 0.0\%. Their episodes are short, and most end in failure.

\para{A model built once is not enough.}
TiPToP also plans in a model of the scene. It builds that model once and executes open loop, so nothing the robot sees or touches afterwards reaches the plan. It is the fastest system in both tables and succeeds least. \method keeps its model synchronized with the scene and checks every step against it (\cref{sec:commit}).

\section{Ablations}
\label{app:ablation}

We remove parts of \method on LIBERO-PRO (LIBERO-10) with both agent models, under the protocol of \cref{sec:setup}. Scene memory is ablated on the real robot in \cref{sec:sessions}.

\begin{itemize}
  \item \emph{Without active perception.} $\W$ and rehearsal stay. The agent cannot move a camera to look, and an undecided step runs on the current estimate.
  \item \emph{Without the world model.} There is no $\W$ and no rehearsal. The agent controls the arm directly from the current RGB-D frame and the robot state.
\end{itemize}

\begin{table}[h]
  \centering
  \footnotesize
  \renewcommand{\arraystretch}{1.15}
  \setlength{\tabcolsep}{4pt}
  \caption{\textbf{Ablations on LIBERO-PRO (LIBERO-10).} Success rate (\%) and mean environment steps per episode.}
  \label{tab:app_ablation}
  \begin{tabular}{@{}lcccc@{}}
    \toprule
    & \multicolumn{2}{c}{Opus~5.5} & \multicolumn{2}{c}{DeepSeek} \\
    \cmidrule(lr){2-3}\cmidrule(l){4-5}
    Variant & SR $\uparrow$ & Steps \dn & SR $\uparrow$ & Steps \dn \\
    \midrule
    \rowcolor{citeblue!12}
    \textbf{\method} & \textbf{82.0} & 966 & \textbf{71.4} & 1{,}061 \\
    w/o active perception & 80.4 & 858 & 69.4 & 915 \\
    w/o world model & 78.6 & 1{,}692 & 65.2 & 2{,}495 \\
    \bottomrule
  \end{tabular}
\end{table}

\para{The world model.}
Without it, the robot does far more. An episode takes 2{,}495 environment steps instead of 1{,}061 with DeepSeek, and 1{,}692 instead of 966 with Opus~5.5 (\cref{tab:app_ablation}). A wrong hypothesis is now found on the robot instead of in rehearsal (\cref{sec:agent}). With DeepSeek, the step count is close to the 2{,}533 of ORA with the same model (\cref{fig:libero_efficiency}), an agent without a world model. Success is lower as well, 65.2\% against 71.4\% with DeepSeek and 78.6\% against 82.0\% with Opus~5.5.

\para{The weaker model gains more.}
With the world model, DeepSeek takes a tenth more steps than Opus~5.5. Without it, its steps more than double, while those of Opus~5.5 grow less. The world model absorbs the trial and error that the weaker model adds.

\para{Active perception.}
Without it, success is slightly lower, 80.4\% against 82.0\% with Opus~5.5 and 69.4\% against 71.4\% with DeepSeek. Undecided steps now run on the current estimate instead of waiting for a look. The robot also takes fewer steps, since no arm moves to look. The change is small next to that of removing the world model, as few steps are undecided in the first place (1.2\% on RoboTwin~2.0, \cref{tab:app_stats}).

\section{Evaluation Details}
\label{app:eval}

\subsection{Metrics}
\label{app:metrics}

The benchmark metrics below average over episodes, including failures (\cref{sec:setup}). \Cref{fig:analysis} reports outcomes by episode (a), final uncertainty by entity (b), and ratios by observation pair (c).

\begin{itemize}
  \item \emph{Success.} The benchmark's own check.
  \item \emph{Time.} Measured on the task clock, which does not count the overhead of the simulator. The limit of an episode is on the same clock, and an episode that reaches it counts as a failure.
  \item \emph{Environment steps.} The control steps the simulator executes for the robot. On LIBERO-PRO one step is 40\,ms of simulated control. The count covers the whole episode, waiting and settling included, so it measures how much the robot does.
  \item \emph{Model calls.} The requests sent to the agent model.
\end{itemize}

\subsection{Real-robot experiments}
\label{app:real}

\para{Platform.}
The robot is a dual-arm ARX~X5 (\cref{sec:setup}). A fixed RealSense D435 looks down on the workspace, and each wrist carries a RealSense D405. All three give RGB-D with 16-bit depth. The harness and the manual are the ones used in simulation.

\para{Tasks.}
Each task has four stages, and each stage is given as one instruction (\cref{tab:app_real_tasks}).

\begin{table}[h]
  \centering
  \footnotesize
  \renewcommand{\arraystretch}{1.15}
  \setlength{\tabcolsep}{3pt}
  \caption{\textbf{Real-robot tasks} and their stages, as scored in \cref{tab:real}.}
  \label{tab:app_real_tasks}
  \begin{tabular}{@{}l>{\raggedright\arraybackslash}p{5.9cm}@{}}
    \toprule
    Task & Stages \\
    \midrule
    Pipetting & P1 first transfer from the beaker to the test tube; P2 refill at the beaker; P3 second transfer to the same tube; P4 return of the pipette \\
    Egg placement & E1--E4 four eggs placed one after another \\
    Block stacking & B1--B4 the pink, dark blue, light blue, and green pieces, each aligned with its peg and placed onto it \\
    \bottomrule
  \end{tabular}
\end{table}

\para{Scoring.}
Each agent runs every task four times. A trial is complete when all four stages succeed with no human intervention. When a stage fails, we reset the scene and evaluate the later stages. Every stage is thus scored over all four trials, which gives 48 stage attempts per agent.

\para{Scene memory.}
The experiment of \cref{sec:sessions} is a checkout sequence of 20 tasks in one workspace (\cref{tab:app_sequence}). The table holds six items, a scanner, and a paper bag. The first task stands the bag up and opens it. The next eighteen take the items one at a time, three tasks per item: pick it up, scan it, and put it into the bag. The last task closes the bag and moves it to the hand-over area. Each task moves one object, and the rest of the scene stays as the task before left it. The sequence runs under three regimes: no memory, the measured joint limits only, and full memory (\cref{fig:memory}). The measure is the time each task takes.

\begin{table}[h]
  \centering
  \footnotesize
  \renewcommand{\arraystretch}{1.15}
  \setlength{\tabcolsep}{3pt}
  \caption{\textbf{The 20 tasks of the scene-memory experiment.} Tasks 2--19 repeat three instructions for six items in this order: pen case, small bottle of drink, medicine box, hand cream, pack of tissues, snack.}
  \label{tab:app_sequence}
  \begin{tabular}{@{}l>{\raggedright\arraybackslash}p{3.75cm}>{\raggedright\arraybackslash}p{2.95cm}@{}}
    \toprule
    Task & Instruction & What changes \\
    \midrule
    1 & Stand the paper bag up and open it & The bag: flat and closed, then upright and open \\
    2--19 & Pick up the [item] from the table & The item: table to hand \\
    & Move the [item] to the scanner and scan its code & The item: held at the scanner \\
    & Put the [item] into the paper bag & The item: scanner to bag \\
    20 & Close the paper bag and move it to the hand-over area & The bag and the six items in it: packing area to hand-over area \\
    \bottomrule
  \end{tabular}
\end{table}

\end{document}